\documentclass[letterpaper]{article} %
\usepackage{aaai2027}  %
\usepackage[hyphens]{url}  %
\usepackage{graphicx} %
\usepackage{natbib}  %
\usepackage{caption} %
\usepackage{algorithm}
\usepackage{algorithmic}

\usepackage{newfloat}
\usepackage{listings}
\DeclareCaptionStyle{ruled}{labelfont=normalfont,labelsep=colon,strut=off} %
\floatstyle{ruled}
\newfloat{listing}{tb}{lst}{}
\floatname{listing}{Listing}

\usepackage{booktabs}

\title{TrustCut: Heterophily-Aware Trusted NCut
for Attributed Graph Clustering (Full Paper)}

\author{
    Longlong Lin\textsuperscript{\rm 1},
    Xuanwei He\textsuperscript{\rm 1},
    Zeli Wang\textsuperscript{\rm 2},
   Tao Jia\textsuperscript{\rm 1,\rm 3} \corresponding
}
\affiliations{
    \textsuperscript{\rm 1}College of Computer and Information Science, Southwest University, Chongqing, China\\
    \textsuperscript{\rm 2}Chongqing University of Posts and Telecommunications, Chongqing, China\\
        \textsuperscript{\rm 3}College of Computer and Information Science, Chongqing Normal University, Chongqing, China\\
    longlonglin@swu.edu.cn, happygame9@swu.edu.cn, zlwang@cqupt.edu.cn, tjia@swu.edu.cn
}

\usepackage{amssymb}

\usepackage{amsthm}
\newtheorem{lemma}{Lemma}
\newtheorem{theorem}{Theorem}

\newcommand{\method}{TrustCut}

\newcommand{\stitle}[1]{\vspace{1ex} \noindent{\bf #1}}

\usepackage{bbding} %
\usepackage{bm}
\usepackage{amsmath}
\usepackage{graphicx}

\usepackage{adjustbox}

\usepackage[table]{xcolor}
\usepackage{multirow}
\usepackage{subfigure}
\usepackage{multirow}
\usepackage{makecell}
\usepackage{array}

\usepackage{booktabs} 

\usepackage{graphicx}
\usepackage{pifont}
\usepackage{xcolor}

\begin{document}
\maketitle

\begin{abstract}
Attributed graph clustering aims to partition nodes by jointly exploiting
graph topology and node attributes without label supervision. However, its effectiveness can deteriorate on heterophilic graphs, where an observed edge represents relational support but does not necessarily indicate that its endpoints belong to the same cluster. Existing methods either directly propagate over such edges or modify the observed topology to enhance homophily, mixing cross-cluster signals, discarding useful relations, or introducing unsupported ones. Moreover, learned transition reliability is typically used only for graph refinement or representation learning, without being directly incorporated into the clustering objective. To address these limitations, we propose TrustCut, a heterophily-aware attributed graph clustering framework  based on the proposed Trusted
NCut. Specifically, TrustCut first derives two representations from attribute and graph-filtering branches, and calibrates observed-edge transition strengths via their fused semantic agreement, yielding a reliability-calibrated transition graph without introducing unsupported edges.
Then, it performs Personalized PageRank-based trust diffusion over the calibrated transition graph to derive a higher-order trusted affinity where proximity supported by consistently reliable paths receives greater weight.  Finally, the resulting affinity graph is directly integrated into the proposed Trusted NCut objective to guide the learning of soft cluster assignments, while Trusted Proximity Alignment and Attribute Distribution Consistency further regularize the learned representations from structural and attribute perspectives. Extensive experiments on ten graphs show that
TrustCut achieves superior performance compared with eleven
baselines across both homophilic and heterophilic settings. 
\end{abstract}

\begin{links}
\link{Code}{https://github.com/swu-graph-lab/TrustCut}
\end{links}

\section{Introduction}
\label{sec:introduction}
Graph clustering is a fundamental graph mining task that partitions nodes into disjoint groups according to their structural connectivity. Classical approaches include spectral clustering, normalized cut (NCut), modularity maximization, and conductance minimization~\cite{shi2000normalized,ng2002spectral,newman2006modularity,DBLP:conf/aaai/LinLJ23,DBLP:conf/kdd/Lin0WZL24,DBLP:journals/tkde/LinWLLQZ25,DBLP:conf/www/LinWLDNZ26}. In many real-world graphs, nodes are additionally associated with informative attributes that provide semantic evidence beyond topology. Attributed graph clustering therefore seeks to jointly exploit graph structure and node attributes without label supervision, and has been widely applied to anomaly identification and online advertising~\cite{chunaev2020community,DBLP:journals/tkde/LinLQWZLLJ26,DBLP:journals/tkde/OuLWYL26}. Recent deep attributed graph clustering methods have further improved performance through graph filtering, clustering-oriented supervision, and contrastive learning~\cite{tu2021dfcn,liu2022dcrn,liu2022simple,liu2023hsan,xie2025fpgc}.

Despite these advances, existing methods often struggle with heterophilic graphs, where observed edges encode relational interactions but cannot be uniformly interpreted as evidence of shared cluster membership, since connected nodes may belong to different clusters~\cite{zhu2020beyond}. Direct propagation over all observed edges may therefore mix information across cluster boundaries. Recent methods mitigate this issue through hybrid filtering, graph augmentation, and neighborhood-level relation modeling~\cite{wen2024ahgfc,li2025ragc,peng2026trustworthy}, demonstrating the importance of selectively exploiting heterophilic connectivity. However, modifying or suppressing observed edges may also discard useful relational support, because heterophilic connections can still define informative paths for message passing. Two limitations therefore remain. First, existing methods do not explicitly separate observed relational support from clustering reliability. The observed topology indicates which relations exist, but these relations should not necessarily contribute equally to clustering. Second, learned relation strengths are typically used only to guide graph propagation, representation learning, or self-supervised objectives, rather than being directly incorporated into the clustering criterion~\cite{wen2024ahgfc,li2025ragc,peng2026trustworthy}. Thus, relation modeling influences partition learning only indirectly through node representations. These limitations suggest that a reliability-calibrated affinity should not merely support representation learning, but should also serve as the graph directly optimized by the clustering objective.

To overcome these limitations, we propose a heterophily-aware attributed graph clustering framework \method{} based on the proposed Trusted NCut. Specifically, \method{} first obtains two representations from a raw-attribute branch and a graph-filtering branch and uses their fused semantic similarity
to calibrate only observed-edge transitions, preserving the support of the original topology without introducing unsupported relations.  Based on the resulting reliability-calibrated transition graph, \method{} then performs Personalized PageRank (PPR)-based higher-order trust diffusion~\cite{page1999pagerank,DBLP:journals/ieeejas/LinL26} to compose calibrated transitions along observed paths.
 Since the contribution of a random walk is determined by the product of its transition probabilities, paths containing weakly reliable transitions naturally receive smaller weights, whereas proximity supported by multiple reliable paths accumulates through diffusion. The resulting higher-order trusted graph is directly used as the affinity structure of Trusted NCut, enabling reliability modeling to guide soft partition learning rather than merely serving as a preprocessing or representation-level signal~\cite{shi2000normalized,bianchi2020mincutpool,tsitsulin2023graph}. Trusted Proximity Alignment (TPA) and Attribute Distribution Consistency (ADC) further regularize the learned representations from structural and attribute perspectives. After training, $K$-means~\cite{macqueen1967kmeans} is applied only to discretize the learned representations into final cluster labels and does not provide training supervision. In a nutshell, our main contributions are summarized as follows:

 \stitle{Observed-Support-Constrained Reliability Calibration.}
We introduce a transition calibration mechanism that explicitly separates observed relational support from clustering reliability. The observed adjacency specifies structurally supported one-hop transitions, while semantic affinity derived from the fused dual-view representation calibrates their strengths without introducing unsupported local relations.

\stitle{Trusted Cut Optimization.}
We compose calibrated transitions along observed paths through PPR-based trust diffusion to construct a higher-order trusted affinity graph. By directly formulating Trusted NCut over this graph, \method{} establishes an objective-level connection between reliability-calibrated affinity construction and partition learning.

\stitle{Comprehensive Empirical Evaluation.}
We conduct extensive experiments on ten homophilic and heterophilic attributed graphs against eleven competitor baselines. These experimental results demonstrate that the proposed \method{} achieves competitive or superior clustering performance.

\section{Related Work}
\label{sec:related-work}

\stitle{Deep attributed graph clustering} aims to partition nodes by jointly learning graph topology and node attributes without label supervision. For example,  SDCN couples autoencoding with graph convolution to integrate structural information into deep clustering~\cite{bo2020sdcn}. DFCN fuses attribute and structure representations for graph clustering~\cite{tu2021dfcn}. DCRN reduces sample-level and feature-level correlations to improve the robustness of learned representations~\cite{liu2022dcrn}. Contrastive graph clustering methods construct self-supervised signals for clustering. For example, SCGC develops a simple contrastive framework for graph clustering~\cite{liu2022simple}, while HSAN mines hard samples with adaptive weights to enhance contrastive deep graph clustering~\cite{liu2023hsan}. More recently, FPGC explores personalized graph clustering by learning feature-personalized node models~\cite{xie2025fpgc}.  However, these methods typically assume that edges provide reliable signals of intra-cluster homophily, an assumption that may not hold in heterophilic graphs, where connected nodes do not necessarily belong to the same cluster \cite{zhu2020beyond}.

\stitle{Heterophily-aware graph clustering} studies how to exploit graph topology when connected nodes may belong to different clusters. The key challenge is not to force observed edges into homophilic same-cluster evidence, but to exploit their relational support while calibrating their clustering reliability. For example, DGCN reconstructs homophilic and heterophilic structures for graph-agnostic clustering~\cite{pan2023beyond}. HoLe learns homophily-enhanced structures to improve graph clustering under unreliable topology~\cite{gu2023homophily}. AHGFC combines low-frequency and high-frequency signals with adaptive hybrid graph filters for multi-view graph clustering~\cite{wen2024ahgfc}. Recent robust and reliable graph clustering methods further improve neighborhood or sample reliability. For example, RAGC enhances robust attributed graph clustering through hybrid-collaborative augmentation and contrastive sample awareness~\cite{li2025ragc}, while NeuCGC introduces neutral neighborhoods to avoid forcing uncertain node pairs into strict positive or negative relations~\cite{peng2026trustworthy}. These studies highlight the importance of reliability modeling in heterophilic graph clustering, but they typically incorporate reliability as a structure-refinement or representation-learning signal before clustering. In contrast, our proposed \method{} makes reliability part of the clustering criterion itself. Namely, it preserves observed topology as relational evidence, distills semantically reliable transitions into a trusted graph, and directly optimizes clustering objectives on this graph.

\section{Preliminaries} %
\label{sec:preliminaries}

Let $\mathcal{G}=(\mathcal{V},\mathcal{E},\mathbf{X})$ be an
attributed graph, where $\mathcal{V}=\{v_1,\ldots,v_n\}$ is the node
set, $\mathcal{E}$ is the observed edge set, and
$\mathbf{X}\in\mathbb{R}^{n\times d}$ is the node attribute matrix. The
observed topology is represented by a nonnegative adjacency matrix
$\mathbf{A}\in\mathbb{R}_{\ge 0}^{n\times n}$, where $A_{ij}>0$
indicates an observed relation between nodes $v_i$ and $v_j$.
Attributed graph clustering aims to partition $\mathcal{V}$ into $K$
disjoint clusters $\mathcal{C}=\{C_1,\ldots,C_K\}$, where
$\bigcup_{k=1}^{K}C_k=\mathcal{V}$ and $C_i\cap C_j=\emptyset$ for
$i\neq j$. Following the standard setting in attributed graph
clustering~\cite{bothorel2015clustering,chunaev2020community,
falih2018community}, the number of clusters $K$ is pre-specified, while
ground-truth labels $\{y_i\}_{i=1}^{n}$ are unavailable during training and
are used only for evaluation and post-hoc analysis. Automatically
inferring \(K\) is orthogonal to this work and is left as future work.

In heterophilic graphs, an observed edge does not necessarily
indicate clustering consistency~\cite{zhu2020beyond,pei2020geomgcn}. We regard $\mathbf{A}$ as observed relational
support rather than direct same-cluster evidence. Thus, observed
edges define where local transitions are allowed, while their transition strengths are calibrated by semantic affinity
derived from the fused representation. We use $\mathbf{H}$ to denote the learned fused representation and
$\mathbf{Q}\in[0,1]^{n\times K}$ to denote the training-time soft assignment
matrix.

\begin{figure*}[t]
    \centering
\includegraphics[width=\textwidth]{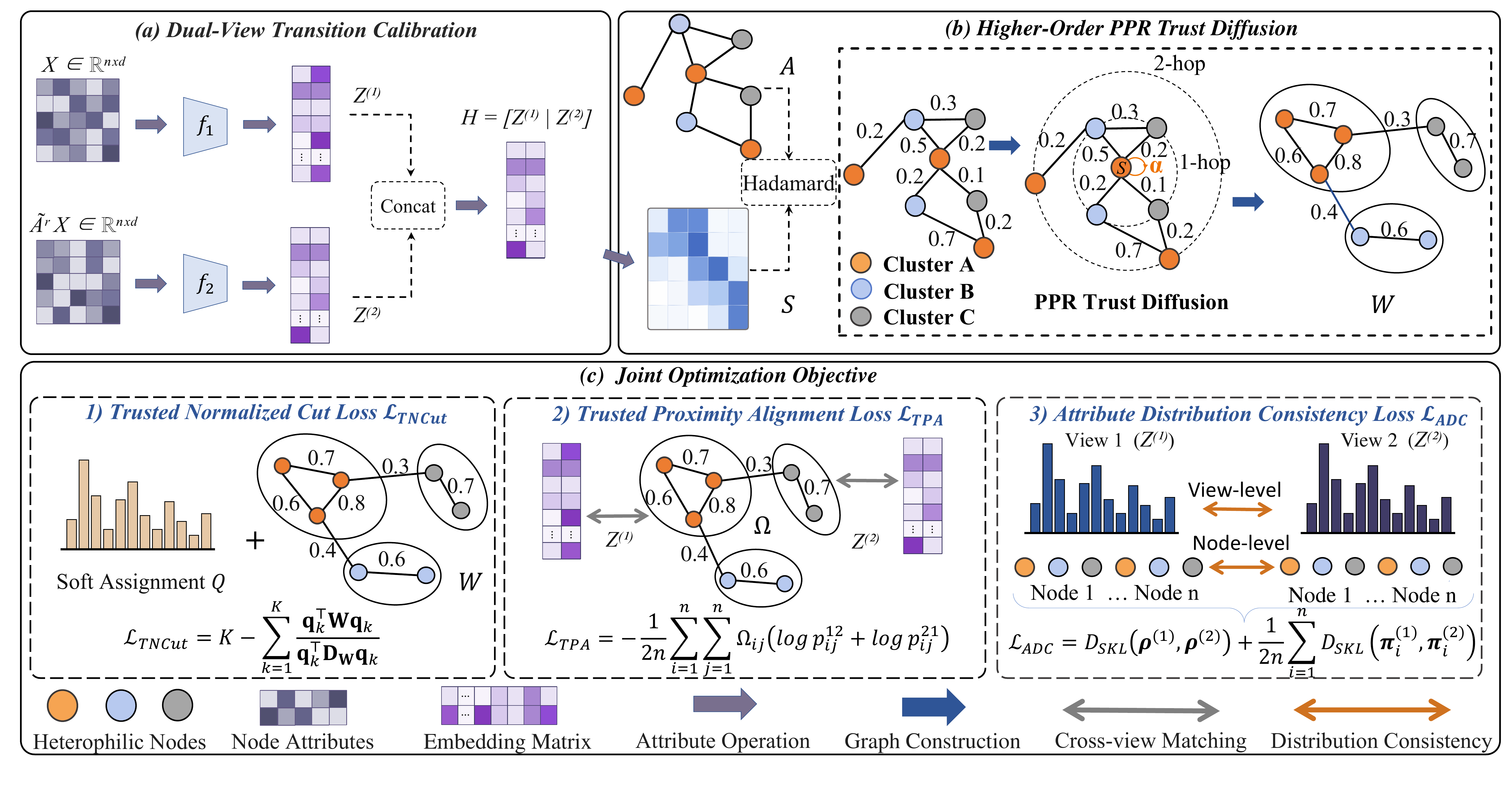} %
    \caption{Overall framework of \method{}. The observed topology provides
relational support, while semantic affinity derived from the fused dual-view representation
calibrates observed-edge transition strengths. PPR-based trust diffusion aggregates
reliability-weighted observed paths into a trusted graph, on which TNCut
optimizes training-time soft cluster assignments. The final labels are
obtained by K-means on the learned fused representation.}
    \label{fig:framework}
\end{figure*}

\section{\method{}: Heterophily-Aware Trusted NCut}
\label{sec:method}

The overall framework of TrustCut is shown in
Figure~\ref{fig:framework}. Our design comprises three core
components. The first estimates transition reliability from raw
and graph-filtered attribute views. The second propagates
calibrated observed transitions through PPR-based trust
diffusion. The third jointly optimizes TNCut, TPA and
ADC.

\subsection{Dual-View Transition Calibration}
\label{subsec:method-reliability-estimation}

Observed edges should not be used as direct clustering-consistent supervision
or uniformly discarded under heterophily. They provide heterophilic relational
path support, while their transition strength is calibrated from two
complementary semantic views. The raw-attribute branch preserves the original semantic
evidence without graph smoothing. The graph-filtering branch
injects local structural context through the observed graph,
but may also absorb mixed signals under strong heterophily.
We therefore estimate transition reliability from node-pair
semantic evidence in the fused representation space, rather than
constructing an independent semantic nearest-neighbor graph. Concretely, the two inputs are
$\mathbf{X}^{(1)}=\mathbf{X}$ and
$\mathbf{X}^{(2)}=\widehat{\mathbf{A}}^{\,r}\mathbf{X}$ \cite{wu2019simplifying,DBLP:conf/mir/YuLLWOJ24},
where $\widehat{\mathbf{A}}$ is the symmetrically normalized
adjacency with self-loops and $r\geq 0$ is the graph-filtering
order. The order $r$ controls topology injection into the
second branch, with $r=0$ recovering the identity
transformation. Even when the two inputs coincide at $r=0$,
they are processed by separately parameterized encoders.
They are encoded as
$\mathbf{Z}^{(1)}=\operatorname{Norm}
(f_1(\mathbf{X}^{(1)}))$ and
$\mathbf{Z}^{(2)}=\operatorname{Norm}
(f_2(\mathbf{X}^{(2)}))$, and the fused representation is
$\mathbf{H}=[\mathbf{Z}^{(1)}\Vert\mathbf{Z}^{(2)}]$.
Using $\mathbf{H}$, we instantiate the fused semantic agreement
as node-pair semantic affinity:
\begin{equation}
    \mathbf{S}
    =
    \operatorname{RowMinMax}
    \left(
    \operatorname{Norm}(\mathbf{H})
    \operatorname{Norm}(\mathbf{H})^{\top}
    \right).
    \label{eq:method-semantic-reliability}
\end{equation}
Here $\operatorname{Norm}(\cdot)$ denotes row-wise $\ell_2$ normalization,
while $\operatorname{RowMinMax}(\cdot)$ independently rescales each row
to $[0,1]$ according to its minimum and maximum values. The resulting
reliability-calibrated transition graph is
\begin{equation}
    \mathbf{G}
    =
    \mathbf{A}\odot\mathbf{S}.
    \label{eq:method-reliability-graph}
\end{equation}
The support of $\mathbf{G}$ is constrained by the observed adjacency:
$G_{ij}>0$ can hold only if $A_{ij}>0$. Therefore, semantic agreement
calibrates the strengths of structurally supported transitions without
introducing unsupported one-hop relations. The calibrated graph
$\mathbf{G}$ is an intermediate transition graph rather than the final
clustering affinity. For a nonnegative affinity matrix $\mathbf{M}$, define its weighted
homophily as
\begin{equation}
h_{\mathbf M}^{\mathrm{off}}
=
\frac{
\sum_{i\neq j}M_{ij}\mathbb I(y_i=y_j)
}{
\sum_{i\neq j}M_{ij}
}.
\label{eq:method-weighted-homophily}
\end{equation}

\textit{For brevity, the detailed proofs of the following lemmas and theorems are provided in Section C of our full paper.}

\begin{lemma}[Weighted-homophily characterization]
\label{lem:semantic-calibration}
We let
$a_{+}=
\sum_{i\neq j}
A_{ij}\mathbb{I}(y_i=y_j)$ and $
a_{-}
=
\sum_{i\neq j}
A_{ij}\mathbb{I}(y_i\neq y_j)$,
and define the average transition reliability on same-cluster and
cross-cluster observed transitions as
$\mu_{+}
=
\frac{
\sum_{i\neq j}A_{ij}S_{ij}\mathbb{I}(y_i=y_j)
}{
a_{+}
}$ and $\mu_{-}=
\frac{
\sum_{i\neq j}A_{ij}S_{ij}\mathbb{I}(y_i\neq y_j)
}{
a_{-}
}.$
Assuming $a_{+}>0$, $a_{-}>0$, and
$a_{+}\mu_{+}+a_{-}\mu_{-}>0$, the weighted homophily of
$\mathbf{G}=\mathbf{A}\odot\mathbf{S}$ satisfies
\begin{equation}
h_{\mathbf G}^{\mathrm{off}}-h_{\mathbf A}^{\mathrm{off}}
=
\frac{
h_{\mathbf A}^{\mathrm{off}}(1-h_{\mathbf A}^{\mathrm{off}})
(\mu_{+}-\mu_{-})
}{
h_{\mathbf A}^{\mathrm{off}}\mu_{+}
+
(1-h_{\mathbf A}^{\mathrm{off}})\mu_{-}
}.
\label{eq:semantic-calibration-law}
\end{equation}
Consequently,
\(h_{\mathbf G}^{\mathrm{off}}\geq h_{\mathbf A}^{\mathrm{off}}\) if and only if
\(\mu_{+}\geq\mu_{-}\).
\end{lemma}

Lemma~\ref{lem:semantic-calibration}  provides a conditional characterization rather than an unconditional
improvement guarantee. Transition calibration increases weighted homophily
when the learned reliability assigns a larger average weight to same-cluster
observed transitions than to cross-cluster transitions. Ground-truth labels
are introduced only for theoretical analysis and are never available during
training. 

\subsection{Iterative Higher-Order PPR Trust Diffusion}
The reliability-calibrated transition graph captures only
one-hop relations. Before row normalization, we remove the
diagonal entries of $\mathbf{G}$ and insert a unit self-loop
only into an otherwise empty row, obtaining
$\widetilde{\mathbf{G}}$. We then define
\begin{equation}
    \mathbf{P}
    =
    \operatorname{RowNorm}(\widetilde{\mathbf{G}}).
    \label{eq:transition-matrix}
\end{equation}
Thus, $\mathbf{P}$ is nonnegative and row-stochastic. Its
off-diagonal support remains restricted to observed edges,
while the added self-loops only handle otherwise empty rows. For restart probability $\alpha\in(0,1)$, the PPR target is
characterized by
\begin{equation}
    \mathbf{T}^{\star}
    =
    \alpha
    \left[\mathbf{I}-(1-\alpha)\mathbf{P}\right]^{-1}
    =
    \alpha\sum_{\ell=0}^{\infty}
    (1-\alpha)^{\ell}\mathbf{P}^{\ell}.
    \label{eq:ppr-target}
\end{equation}
Here, the inverse only characterizes the diffusion target and
is not explicitly computed. Instead, we evaluate the target
through the sparse fixed-point iteration
\begin{equation}
    \widetilde{\mathbf{T}}^{(0)}
    =
    \alpha\mathbf{I},
    \qquad
    \widetilde{\mathbf{T}}^{(\ell+1)}
    =
    \alpha\mathbf{I}
    +(1-\alpha)\mathbf{P}
    \widetilde{\mathbf{T}}^{(\ell)}.
    \label{eq:ppr-iteration}
\end{equation}
After $L$ iterations,
   $\widetilde{\mathbf{T}}^{(L)}
    =
    \alpha\sum_{\ell=0}^{L}
    (1-\alpha)^{\ell}\mathbf{P}^{\ell}.$
Because $\mathbf{P}$ is row-stochastic, we have
\begin{equation}
    \max_i
    \left\|
    \mathbf{T}^{\star}_{i:}
    -
    \widetilde{\mathbf{T}}^{(L)}_{i:}
    \right\|_1
    \le
    (1-\alpha)^{L+1}.
    \label{eq:ppr-error}
\end{equation}
For a prescribed tolerance
$\varepsilon_{\mathrm{ppr}}\in(0,1)$, we set
\begin{equation}
    L
    =
    \max\left\{
    0,\,
    \left\lceil
    \frac{\log\varepsilon_{\mathrm{ppr}}}
         {\log(1-\alpha)}
    \right\rceil-1
    \right\}.
    \label{eq:ppr-iterations}
\end{equation}
The final trusted graph is constructed as
\[
    \mathbf{W}
    =
    \operatorname{Sym}\!\left(
    \operatorname{RowNorm}\!\left(
    \operatorname{TopK}_{k_w}
    \left(\widetilde{\mathbf{T}}^{(L)}\right)
    \right)\right),
\]
where
$\operatorname{Sym}(\mathbf{M})
=(\mathbf{M}+\mathbf{M}^{\top})/2$.

\begin{theorem}
\label{thm:complexity}
Let $n$ be the number of nodes,
$m=\operatorname{nnz}(\mathbf{A})$ the number of observed edge entries,
$d_h$ the dimension of the fused representation,
$L$ the number of sparse diffusion iterations, and
$k_w$ the number of trusted neighbors retained for each node.
Constructing the trusted graph $\mathbf{W}$ takes
$
\mathcal{O}\!\left(
n^2d_h + Lmn + n^2\log(1+k_w)
\right)$
time and
$\mathcal{O}(n^2+m+nd_h)$ space.
For sparse attributed graphs with $m=\mathcal{O}(n)$ and fixed $d_h$, $\alpha$, $\varepsilon_{\mathrm{ppr}}$, and $k_w$, we have
$L=\mathcal{O}(1)$; therefore, the construction takes
$\mathcal{O}(n^2)$ time and $\mathcal{O}(n^2)$ space.
\end{theorem}

\subsection{Joint Optimization Objective}
In this subsection, we introduce three objectives for joint model optimization. Specifically, Trusted NCut is employed as the clustering objective, whereas TPA and ADC function as two auxiliary regularizers. TPA transfers trusted proximity from
$\mathbf{W}$ into the representation space, while ADC stabilizes the two
attribute-induced views at the distribution level. Neither auxiliary term
constructs the trusted graph or replaces TNCut as the main partition-oriented
objective.

\stitle{Trusted NCut.}
The trusted graph should not merely regularize embeddings; it defines the
training-time graph partition objective under heterophily. We formulate
Trusted NCut (TNCut), denoted as
$\mathcal{L}_{\mathrm{TNCut}}$, on $\mathbf{W}$. TNCut is optimized on
$\mathbf{W}$, the PPR-derived trusted graph, rather than directly on
$\mathbf{A}$ or $\mathbf{A}\odot\mathbf{S}$. This is why the objective is
heterophily-aware: unreliable one-hop edges are not used uniformly, while
reliable multi-hop affinities can contribute to graph partitioning.
Consider a hard partition $\mathcal{C}=\{C_1,\ldots,C_K\}$ with indicator
vector $\mathbf{y}_k\in\{0,1\}^{n}$ for cluster $C_k$ and trusted degree
matrix $\mathbf{D}_{\mathbf{W}}=\operatorname{diag}(\mathbf{W}\mathbf{1})$.
The hard TNCut objective is the complement of normalized association,
$\operatorname{TNCut}(\mathcal{C};\mathbf{W})
=K-\sum_{k=1}^{K}
(\mathbf{y}_k^\top\mathbf{W}\mathbf{y}_k)/
(\mathbf{y}_k^\top\mathbf{D}_{\mathbf{W}}\mathbf{y}_k)$. Because the hard
objective is discrete, we introduce a differentiable soft partition for
training the TNCut objective
$\mathbf{Q}=\operatorname{softmax}(g_\psi(\mathbf{H}))$.

\begin{lemma}
\label{prop:tncut-relaxation}
Let
\(\mathcal{C}=\{C_1,\ldots,C_K\}\) be a hard partition with indicator
vectors \(\mathbf{y}_k\in\{0,1\}^{n}\), and let
\(\mathbf{D}_{\mathbf{W}}
=\operatorname{diag}(\mathbf{W}\mathbf{1})\).
For the final nonnegative symmetric trusted graph \(\mathbf{W}\),
$K-  \sum_{k=1}^{K}
\frac{
\mathbf{y}_k^\top\mathbf{W}\mathbf{y}_k
}{
\mathbf{y}_k^\top
\mathbf{D}_{\mathbf{W}}
\mathbf{y}_k
}
=
\operatorname{NCut}(\mathcal{C};\mathbf{W}).$
\end{lemma}

Replacing the hard indicator \(\mathbf{y}_k\) with the soft assignment
vector \(\mathbf{q}_k\), we have
\begin{equation}
\label{eq:method-tncut}
 \mathcal{L}_{\mathrm{TNCut}}
=
K-
\sum_{k=1}^{K}
\frac{
\mathbf{q}_k^\top\mathbf{W}\mathbf{q}_k
}{
\mathbf{q}_k^\top
\mathbf{D}_{\mathbf{W}}
\mathbf{q}_k
}.   
\end{equation}
Equation~\eqref{eq:method-tncut} defines an NCut-style differentiable training
surrogate that coincides with discrete NCut for hard indicator
assignments, as established in Lemma~\ref{prop:tncut-relaxation}.

\stitle{Trusted Proximity Alignment.}
The trusted graph provides a soft proximity distribution for stabilizing the
two view encoders. To construct the alignment target, we set the diagonal entries of
$\mathbf{W}$ to one and row-normalize the result. Specifically, let
$\widetilde{\mathbf{W}}$ share the off-diagonal entries of $\mathbf{W}$ and
satisfy $\widetilde{W}_{ii}=1$; then
$\boldsymbol{\Omega}
=\operatorname{RowNorm}(\widetilde{\mathbf{W}})$.
The resulting distribution specifies the trusted cross-view proximity of each
node. For
$\mathbf{z}^{(v)}_i$, the $i$th row of $\mathbf{Z}^{(v)}$, we define the
cross-view matching probabilities as
\begin{align}
    p_{ij}^{12}
    &=
    \frac{
    \exp((\mathbf{z}^{(1)}_i)^\top\mathbf{z}^{(2)}_j/\tau_c)
    }{
    \sum_{m=1}^{n}
    \exp((\mathbf{z}^{(1)}_i)^\top\mathbf{z}^{(2)}_m/\tau_c)
    },
    \nonumber\\
    p_{ij}^{21}
    &=
    \frac{
    \exp((\mathbf{z}^{(2)}_i)^\top\mathbf{z}^{(1)}_j/\tau_c)
    }{
    \sum_{m=1}^{n}
    \exp((\mathbf{z}^{(2)}_i)^\top\mathbf{z}^{(1)}_m/\tau_c)
    },
    \label{eq:method-cross-view-prob}
\end{align}
with alignment temperature $\tau_c = 0.2$. The TPA loss is
\begin{equation}
    \mathcal L_{\mathrm{TPA}}
    =
    -\frac{1}{2n}
    \sum_{i=1}^{n}
    \sum_{j=1}^{n}
    \Omega_{ij}
    \left(
    \log p_{ij}^{12}
    +
    \log p_{ij}^{21}
    \right).
    \label{eq:method-align-loss}
\end{equation}
This objective transfers trusted proximity into the
representation used by final K-means.

\stitle{Attribute Distribution Consistency.}
Inspired by distribution consistency regularization in reliable graph
clustering, we use an attribute distribution consistency term as an auxiliary
stabilizer~\cite{peng2026trustworthy}. ADC does not directly consume either $\mathbf A$ or
$\mathbf W$; it regularizes the distributions of the two
learned view representations. When $r>0$, the second
representation remains indirectly topology-dependent through
$\widehat{\mathbf A}^{\,r}\mathbf X$. Let
$\boldsymbol{\rho}^{(v)}
=\operatorname{softmax}(\operatorname{vec}(\mathbf{Z}^{(v)})/\tau_{\mathrm{adc}})$
be the flattened feature distribution and
$\boldsymbol{\pi}^{(v)}_i
=\operatorname{softmax}(\mathbf{z}^{(v)}_i/\tau_{\mathrm{adc}})$ be the
row-wise feature distribution, where $\tau_{\mathrm{adc}}=0.1$ is a fixed ADC
temperature and is not shared with the alignment temperature $\tau_c$. Define
$D_{\mathrm{SKL}}(\mathbf{a},\mathbf{b})
=D_{\mathrm{KL}}(\mathbf{a}\Vert\mathbf{b})
+D_{\mathrm{KL}}(\mathbf{b}\Vert\mathbf{a})$. The ADC loss is defined as follows:
\begin{equation}\small
    \mathcal{L}_{\mathrm{ADC}}
    =
    D_{\mathrm{SKL}}(
    \boldsymbol{\rho}^{(1)},
    \boldsymbol{\rho}^{(2)})
    +
    \frac{1}{2n}
    \sum_{i=1}^{n}
    D_{\mathrm{SKL}}(
    \boldsymbol{\pi}^{(1)}_i,
    \boldsymbol{\pi}^{(2)}_i).
    \label{eq:method-adc}
\end{equation}
ADC reduces view-level drift and node-level distribution
mismatch without directly modifying $\mathbf W$.

\stitle{Training and Inference.}
The full training objective is
\begin{equation}
    \mathcal{L}
    =
    \lambda_{\mathrm{TNCut}}\mathcal{L}_{\mathrm{TNCut}}
    +
    \lambda_{\mathrm{TPA}}\mathcal{L}_{\mathrm{TPA}}
    +
    \lambda_{\mathrm{ADC}}\mathcal{L}_{\mathrm{ADC}}.
    \label{eq:method-full-objective}
\end{equation}
After optimization, K-means is applied to the fused
representation
$\mathbf H=[\mathbf Z^{(1)}\Vert\mathbf Z^{(2)}]$
to obtain the final labels. The soft assignment $\mathbf Q$
is used only as a differentiable training signal for TNCut
and is not used as the final clustering output.

\section{Experimental Evaluation}
\label{sec:experiments}

\subsection{Experimental Setup}
\label{subsec:exp-setup}

\stitle{Datasets.}
We evaluate our \method{} on ten widely used  datasets (Table~\ref{tab:dataset-statistics})~\cite{tu2021dfcn,liu2022dcrn,liu2022simple,liu2023hsan,xie2025fpgc,pan2023beyond,gu2023homophily,wen2024ahgfc,li2025ragc,peng2026trustworthy}, including five homophilic graphs
(Cora, CiteSeer, ACM, Photo, and Computers) and five heterophilic graphs
(Texas, Cornell, Wisconsin, Chameleon, and Squirrel). %

\stitle{Baselines.}
We compare \method{} with eleven representative methods covering different
attributed graph clustering paradigms (details in Related Work). SDCN~\cite{bo2020sdcn},
DFCN~\cite{tu2021dfcn}, DCRN~\cite{liu2022dcrn},
SCGC~\cite{liu2022simple}, HSAN~\cite{liu2023hsan}, and
FPGC~\cite{xie2025fpgc} represent deep clustering, representation fusion,
and contrastive learning approaches. DGCN~\cite{pan2023beyond},
HoLe~\cite{gu2023homophily}, and AHGFC~\cite{wen2024ahgfc} address
heterophily or unreliable graph structures, while RAGC~\cite{li2025ragc}
and NeuCGC~\cite{peng2026trustworthy} model robust or reliable
neighborhood supervision. %

\stitle{Metrics.}
We evaluate the clustering quality using the following well-known metrics: Accuracy (ACC), F1-score (F1), Adjusted Rand Index (ARI), and Normalized Mutual Information (NMI). Higher values
indicate better performance for all four metrics. Results are reported as mean$\pm$std over five independent runs.

\stitle{Parameters.} To ensure a fair evaluation, we adopt the official configurations or author-recommended settings for each baseline whenever they are available. When a dataset-specific configuration is unavailable, we search
within the ranges specified in the corresponding paper and follow
the evaluation protocol of its released implementation. Our \method{} contains the following main parameters: graph-filtering
order $r$, PPR restart probability $\alpha$, trusted-neighborhood size
$k_w$, and the loss weights
$\lambda_{\mathrm{TNCut}}$, $\lambda_{\mathrm{TPA}}$, and
$\lambda_{\mathrm{ADC}}$. The alignment and ADC temperatures are fixed to
$\tau_c=0.2$ and $\tau_{\mathrm{adc}}=0.1$, respectively, across all
datasets. Dataset-specific learning rates, training epochs, graph-construction
parameters, and objective weights are provided in  our full paper.

\begin{table}[t]
    \centering
    \setlength{\tabcolsep}{2.2pt}
    \renewcommand{\arraystretch}{1}
    \resizebox{\columnwidth}{!}{%
    \begin{tabular}{lrrrrr}
        \toprule
        Dataset
        & \#Nodes
        & \#Edges
        & \#Attributes
        & \#Clusters
        & HR \\
        \midrule

        Texas
        & 183
        & 325
        & 1,703
        & 5
        & 0.06 \\

        Wisconsin
        & 251
        & 515
        & 1,703
        & 5
        & 0.18 \\

        Cornell
        & 183
        & 298
        & 1,703
        & 5
        & 0.12 \\

        Squirrel
        & 5,201
        & 217,073
        & 2,089
        & 5
        & 0.22 \\

        Chameleon
        & 2,277
        & 36,101
        & 2,325
        & 5
        & 0.23 \\

        \midrule

        Cora
        & 2,708
        & 10,556
        & 1,433
        & 7
        & 0.81 \\

        CiteSeer
        & 3,327
        & 9,104
        & 3,703
        & 6
        & 0.74 \\

        ACM
        & 3,025
        & 26,256
        & 1,870
        & 3
        & 0.82 \\

        Photo
        & 7,650
        & 238,162
        & 745
        & 8
        & 0.83 \\

        Computers
        & 13,752
        & 491,722
        & 767
        & 10
        & 0.78 \\

        \bottomrule
    \end{tabular}%
    }
        \caption{Statistics of datasets. HR denotes the off-diagonal edge homophily ratio computed on the corresponding observed graph~\cite{zhu2020beyond}.} 
    \label{tab:dataset-statistics}\vspace{-0.3cm}
\end{table}

\begin{table*}[!t]
\centering
\renewcommand{\arraystretch}{1.2}
\begin{small}
\setlength{\tabcolsep}{2.6pt}
\resizebox{\textwidth}{!}{%
\begin{tabular}{c|cccc | cccc | cccc | c}
\hline
\multirow{2}{*}{\bf Method}
& \multicolumn{4}{c|}{\bf{\em Cora}}
& \multicolumn{4}{c|}{\bf{\em ACM}}
& \multicolumn{4}{c|}{\bf{\em Photo}}
& \multirow{2}{*}{\bf  Rank $\downarrow$} \\
\cline{2-13}
& ACC $\uparrow$ & F1 $\uparrow$ & NMI $\uparrow$ & ARI $\uparrow$
& ACC $\uparrow$ & F1 $\uparrow$ & NMI $\uparrow$ & ARI $\uparrow$
& ACC $\uparrow$ & F1 $\uparrow$ & NMI $\uparrow$ & ARI $\uparrow$ \\
\hline
\textsf{SDCN}~\cite{bo2020sdcn} & $56.0_{\pm 2.6}$ & $48.6_{\pm 4.1}$ & $34.6_{\pm 3.0}$ & $29.2_{\pm 2.3}$ & $90.0_{\pm 0.5}$ & $90.0_{\pm 0.5}$ & $66.8_{\pm 1.5}$ & $72.7_{\pm 1.3}$ & $57.1_{\pm 2.0}$ & $41.5_{\pm 4.0}$ & $45.4_{\pm 2.5}$ & $38.0_{\pm 2.0}$ & 8.7 \\
\textsf{DFCN}~\cite{tu2021dfcn} & $72.6_{\pm 0.6}$ & $68.0_{\pm 0.7}$ & $53.6_{\pm 1.0}$ & $49.3_{\pm 1.1}$ & $90.9_{\pm 0.1}$ & $90.8_{\pm 0.1}$ & $69.7_{\pm 0.3}$ & $75.1_{\pm 0.3}$ & $77.3_{\pm 0.1}$ & $72.0_{\pm 0.1}$ & $68.8_{\pm 0.4}$ & $60.4_{\pm 0.3}$ & 6.3 \\
\textsf{DCRN}~\cite{liu2022dcrn} & $73.8_{\pm 0.1}$ & $64.9_{\pm 0.2}$ & $56.3_{\pm 0.2}$ & $53.6_{\pm 0.2}$ & $92.0_{\pm 0.1}$ & $92.3_{\pm 0.1}$ & $72.8_{\pm 0.3}$ & $78.6_{\pm 0.6}$ & $79.7_{\pm 0.1}$ & $73.7_{\pm 0.2}$ & \underline{72.1}$_{\pm 0.4}$ & \underline{63.2}$_{\pm 0.3}$ & 4.5 \\
\textsf{SCGC}~\cite{liu2022simple} & $73.2_{\pm 1.5}$ & $70.3_{\pm 2.1}$ & $55.6_{\pm 0.9}$ & $51.5_{\pm 1.9}$ & $89.8_{\pm 0.5}$ & $89.7_{\pm 0.5}$ & $66.7_{\pm 1.1}$ & $72.4_{\pm 1.0}$ & $77.4_{\pm 0.3}$ & $72.2_{\pm 0.9}$ & $67.6_{\pm 0.8}$ & $58.4_{\pm 0.7}$ & 7.1 \\
\textsf{HSAN}~\cite{liu2023hsan} & $77.0_{\pm 0.6}$ & $75.3_{\pm 1.2}$ & \underline{59.1}$_{\pm 0.8}$ & $57.0_{\pm 1.2}$ & $89.7_{\pm 0.2}$ & $89.7_{\pm 0.2}$ & $66.8_{\pm 0.6}$ & $72.3_{\pm 0.6}$ & $77.3_{\pm 0.3}$ & $71.8_{\pm 0.2}$ & $67.1_{\pm 0.3}$ & $58.0_{\pm 0.5}$ & 6.5 \\
\textsf{FPGC}~\cite{xie2025fpgc} & \underline{77.8}$_{\pm 1.3}$ & \underline{76.4}$_{\pm 0.6}$ & $58.8_{\pm 1.6}$ & $57.3_{\pm 4.5}$ & $89.9_{\pm 1.9}$ & $89.9_{\pm 1.9}$ & $66.4_{\pm 2.3}$ & $72.4_{\pm 4.1}$ & $69.1_{\pm 1.2}$ & $66.0_{\pm 1.0}$ & $56.3_{\pm 1.1}$ & $46.3_{\pm 1.6}$ & 6.3 \\
\textsf{DGCN}~\cite{pan2023beyond} & $42.9_{\pm 1.0}$ & $35.6_{\pm 6.5}$ & $24.5_{\pm 2.8}$ & $18.9_{\pm 1.7}$ & $61.1_{\pm 4.2}$ & $61.0_{\pm 4.5}$ & $26.2_{\pm 5.7}$ & $26.4_{\pm 5.6}$ & $30.8_{\pm 2.5}$ & $16.4_{\pm 4.6}$ & $8.6_{\pm 3.8}$ & $3.7_{\pm 1.6}$ & 11.7 \\
\textsf{HoLe}~\cite{gu2023homophily} & $73.6_{\pm 1.1}$ & $69.8_{\pm 0.2}$ & $57.9_{\pm 0.4}$ & $52.3_{\pm 0.8}$ & \underline{93.0}$_{\pm 0.1}$ & \underline{93.0}$_{\pm 0.1}$ & \underline{74.7}$_{\pm 0.2}$ & \underline{80.3}$_{\pm 0.2}$ & $56.7_{\pm 1.2}$ & $44.6_{\pm 1.8}$ & $54.0_{\pm 0.3}$ & $39.6_{\pm 0.9}$ & 6.0 \\
\textsf{AHGFC}~\cite{wen2024ahgfc} & $35.9_{\pm 2.1}$ & $31.5_{\pm 2.3}$ & $11.6_{\pm 2.1}$ & $10.0_{\pm 2.2}$ & $88.1_{\pm 0.5}$ & $87.4_{\pm 0.2}$ & $68.7_{\pm 0.4}$ & $69.9_{\pm 0.4}$ & $39.7_{\pm 1.2}$ & $34.2_{\pm 2.2}$ & $24.6_{\pm 2.6}$ & $18.0_{\pm 2.6}$ & 10.9 \\
\textsf{RAGC}~\cite{li2025ragc} & $77.7_{\pm 0.5}$ & $76.0_{\pm 0.2}$ & \textbf{60.0}$_{\pm 0.5}$ & \textbf{58.4}$_{\pm 2.6}$ & $89.6_{\pm 0.1}$ & $89.6_{\pm 0.1}$ & $66.6_{\pm 0.4}$ & $72.0_{\pm 0.4}$ & $78.3_{\pm 0.2}$ & $72.3_{\pm 0.1}$ & $67.7_{\pm 0.3}$ & $59.7_{\pm 0.8}$ & 5.5 \\
\textsf{NeuCGC}~\cite{peng2026trustworthy} & $76.5_{\pm 0.6}$ & $75.5_{\pm 0.6}$ & $58.4_{\pm 0.6}$ & $55.5_{\pm 1.3}$ & $92.3_{\pm 0.3}$ & $92.3_{\pm 0.3}$ & $73.2_{\pm 0.7}$ & $78.6_{\pm 0.7}$ & \underline{81.7}$_{\pm 0.5}$ & \underline{80.6}$_{\pm 0.7}$ & $71.6_{\pm 0.7}$ & \underline{63.2}$_{\pm 0.8}$ & \underline{3.5} \\
\hline
\textsf{\method{}} (ours)& \textbf{78.0}$_{\pm 1.3}$ & \textbf{76.6}$_{\pm 1.6}$ & \textbf{60.0}$_{\pm 1.8}$ & \underline{57.4}$_{\pm 1.7}$ & \textbf{93.6}$_{\pm 0.2}$ & \textbf{93.6}$_{\pm 0.2}$ & \textbf{76.8}$_{\pm 0.5}$ & \textbf{81.9}$_{\pm 0.4}$ & \textbf{82.6}$_{\pm 0.5}$ & \textbf{81.5}$_{\pm 0.5}$ & \textbf{74.8}$_{\pm 1.0}$ & \textbf{65.5}$_{\pm 1.4}$ & \textbf{1.1} \\
\hline
\multirow{2}{*}{\bf Method}
& \multicolumn{4}{c|}{\bf{\em Texas}}
& \multicolumn{4}{c|}{\bf{\em Cornell}}
& \multicolumn{4}{c|}{\bf{\em Chameleon}}
& \multirow{2}{*}{\bf Rank $\downarrow$} \\
\cline{2-13}
& ACC $\uparrow$ & F1 $\uparrow$ & NMI $\uparrow$ & ARI $\uparrow$
& ACC $\uparrow$ & F1 $\uparrow$ & NMI $\uparrow$ & ARI $\uparrow$
& ACC $\uparrow$ & F1 $\uparrow$ & NMI $\uparrow$ & ARI $\uparrow$ \\
\hline
\textsf{SDCN}~\cite{bo2020sdcn} & $58.2_{\pm 2.8}$ & $24.2_{\pm 4.6}$ & $10.4_{\pm 4.1}$ & $9.4_{\pm 6.7}$ & $52.3_{\pm 2.1}$ & $31.9_{\pm 2.3}$ & $16.2_{\pm 0.9}$ & $12.3_{\pm 1.0}$ & $30.4_{\pm 0.4}$ & $19.7_{\pm 3.6}$ & $7.6_{\pm 0.4}$ & $5.8_{\pm 0.7}$ & 9.9 \\
\textsf{DFCN}~\cite{tu2021dfcn} & $52.4_{\pm 1.5}$ & $29.0_{\pm 1.7}$ & $10.2_{\pm 2.5}$ & $18.8_{\pm 3.3}$ & $56.3_{\pm 1.4}$ & $32.7_{\pm 1.6}$ & $10.4_{\pm 2.7}$ & $14.2_{\pm 3.6}$ & $35.4_{\pm 0.2}$ & $30.0_{\pm 0.2}$ & $13.7_{\pm 0.5}$ & $9.4_{\pm 0.3}$ & 7.8 \\
\textsf{DCRN}~\cite{liu2022dcrn} & $51.6_{\pm 1.3}$ & $29.6_{\pm 1.0}$ & $10.3_{\pm 1.6}$ & $17.9_{\pm 2.9}$ & $51.8_{\pm 1.0}$ & $29.5_{\pm 0.9}$ & $8.1_{\pm 1.7}$ & $13.5_{\pm 1.5}$ & $33.3_{\pm 0.2}$ & $27.1_{\pm 0.1}$ & $9.6_{\pm 0.3}$ & $5.5_{\pm 0.1}$ & 10.0 \\
\textsf{SCGC}~\cite{liu2022simple} & $52.5_{\pm 3.0}$ & $28.9_{\pm 2.9}$ & $11.5_{\pm 1.6}$ & $15.5_{\pm 4.4}$ & $52.3_{\pm 1.8}$ & $32.5_{\pm 1.0}$ & $9.2_{\pm 2.0}$ & $14.3_{\pm 2.5}$ & $35.0_{\pm 0.9}$ & $31.7_{\pm 1.7}$ & $15.3_{\pm 2.1}$ & $9.7_{\pm 1.9}$ & 8.0 \\
\textsf{HSAN}~\cite{liu2023hsan} & $58.0_{\pm 2.4}$ & $33.7_{\pm 4.2}$ & $15.4_{\pm 3.6}$ & $21.6_{\pm 4.7}$ & $56.6_{\pm 2.1}$ & $32.1_{\pm 3.6}$ & $11.5_{\pm 2.3}$ & $17.7_{\pm 3.2}$ & $34.8_{\pm 0.7}$ & $32.4_{\pm 1.8}$ & $11.0_{\pm 2.8}$ & $7.1_{\pm 0.7}$ & 6.8 \\
\textsf{FPGC}~\cite{xie2025fpgc} & $54.3_{\pm 5.0}$ & $30.7_{\pm 1.2}$ & $16.0_{\pm 1.8}$ & $19.0_{\pm 4.3}$ & $48.3_{\pm 1.0}$ & $38.5_{\pm 0.7}$ & $20.3_{\pm 1.2}$ & $15.7_{\pm 1.3}$ & $41.0_{\pm 0.9}$ & $37.3_{\pm 0.3}$ & $16.0_{\pm 0.4}$ & $10.2_{\pm 0.5}$ & 5.6 \\
\textsf{DGCN}~\cite{pan2023beyond} & $58.9_{\pm 2.8}$ & $27.3_{\pm 6.6}$ & $13.7_{\pm 4.8}$ & $17.6_{\pm 8.5}$ & $49.6_{\pm 4.3}$ & $20.7_{\pm 3.3}$ & $3.5_{\pm 1.4}$ & $1.5_{\pm 3.1}$ & $35.8_{\pm 1.4}$ & $32.7_{\pm 2.3}$ & $12.5_{\pm 2.2}$ & $8.1_{\pm 1.1}$ & 8.7 \\
\textsf{HoLe}~\cite{gu2023homophily} & $38.5_{\pm 0.6}$ & $28.9_{\pm 1.4}$ & $6.5_{\pm 1.3}$ & $5.5_{\pm 0.5}$ & $42.8_{\pm 0.3}$ & $35.6_{\pm 0.2}$ & $18.0_{\pm 0.2}$ & $10.8_{\pm 0.3}$ & $31.8_{\pm 0.0}$ & $31.5_{\pm 0.0}$ & $11.6_{\pm 0.0}$ & $8.4_{\pm 0.1}$ & 9.6 \\
\textsf{AHGFC}~\cite{wen2024ahgfc} & \underline{70.3}$_{\pm 1.0}$ & $45.7_{\pm 4.5}$ & \underline{39.3}$_{\pm 5.6}$ & \underline{45.3}$_{\pm 3.1}$ & $65.0_{\pm 2.0}$ & \underline{54.5}$_{\pm 1.5}$ & $37.1_{\pm 2.9}$ & \underline{43.2}$_{\pm 4.4}$ & \underline{43.2}$_{\pm 0.3}$ & \textbf{41.6}$_{\pm 1.1}$ & $21.5_{\pm 0.4}$ & \underline{16.2}$_{\pm 0.7}$ & \underline{2.3} \\
\textsf{RAGC}~\cite{li2025ragc} & $57.4_{\pm 0.0}$ & $31.6_{\pm 9.4}$ & $14.0_{\pm 1.2}$ & $25.5_{\pm 1.4}$ & $53.7_{\pm 1.6}$ & $45.2_{\pm 2.0}$ & $29.0_{\pm 9.9}$ & $29.1_{\pm 2.5}$ & $37.1_{\pm 0.0}$ & $35.4_{\pm 0.5}$ & $10.2_{\pm 2.8}$ & $8.1_{\pm 1.1}$ & 5.7 \\
\textsf{NeuCGC}~\cite{peng2026trustworthy} & $68.5_{\pm 1.9}$ & \underline{47.0}$_{\pm 2.7}$ & $34.7_{\pm 2.7}$ & $39.6_{\pm 4.9}$ & \underline{67.6}$_{\pm 1.9}$ & $54.4_{\pm 3.6}$ & \underline{40.2}$_{\pm 3.3}$ & $43.1_{\pm 4.7}$ & $42.3_{\pm 0.3}$ & \underline{40.9}$_{\pm 1.9}$ & \underline{22.7}$_{\pm 0.3}$ & $14.7_{\pm 0.6}$ & 2.6 \\
\hline
\textsf{\method{}} (ours) & \textbf{72.6}$_{\pm 1.0}$ & \textbf{51.9}$_{\pm 2.6}$ & \textbf{41.2}$_{\pm 2.5}$ & \textbf{45.7}$_{\pm 2.4}$ & \textbf{70.5}$_{\pm 1.2}$ & \textbf{55.4}$_{\pm 1.7}$ & \textbf{42.8}$_{\pm 2.5}$ & \textbf{46.8}$_{\pm 2.4}$ & \textbf{43.6}$_{\pm 0.5}$ & $40.2_{\pm 2.3}$ & \textbf{23.3}$_{\pm 0.6}$ & \textbf{16.4}$_{\pm 0.7}$ & \textbf{1.2} \\
\hline
\end{tabular}%
}
\end{small}
\caption{Performance comparison with baselines. Results are mean$\pm$std over five independent runs. The best and second-best results are highlighted in \textbf{bold} and \underline{underlined}, respectively. Rank is computed separately over the 12 dataset--metric pairs within each benchmark group, and lower is better.}
\label{tab:overall-performance}
\end{table*}

\begin{figure*}[t!]
    \centering
    \includegraphics[width=0.97\textwidth]{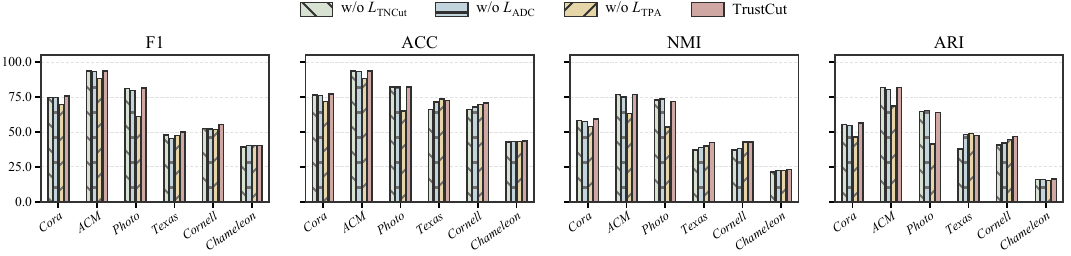}
    \vspace{-0.25cm}
    \caption{Ablation study of different components evaluated by F1, ACC, NMI, and ARI metrics.}
    \label{fig:ablation_loss}
    \vspace{-0.35cm}
\end{figure*}

\subsection{Performance Comparison with Baselines}
\label{subsec:performance-comparison}
Table~\ref{tab:overall-performance} reports the clustering performance of
\method{} and the compared baselines. Three observations follow. (1) \method{} achieves the best overall ranking under both homophilic and
heterophilic settings. Specifically, it obtains an Avg. Rank of 1.1 on the
homophilic benchmarks and 1.2 on the heterophilic benchmarks, outperforming
the corresponding second-best results of 3.5 and 2.3. This advantage stems from directly optimizing TNCut over the constructed
higher-order trusted affinity, rather than using reliability only for graph
preprocessing or representation learning. (2) On the homophilic benchmarks, \method{} consistently achieves strong
performance on Cora, ACM, and Photo.
Most existing deep attributed graph clustering methods learn representations
through graph convolution, feature fusion, or self-supervised objectives, but
typically use the observed topology as a fixed propagation structure or direct
neighborhood evidence. Although this assumption is generally effective under
homophily, observed edges may still contain noisy or clustering-irrelevant
relations. In contrast, \method{} preserves observed edges as relational
support while calibrating their transition reliability and aggregating
reliable multi-hop proximity. This enables the model to exploit informative
homophilic structure without uniformly trusting every observed edge. (3) On the heterophilic benchmarks, \method{} leads all four
metrics on Texas and Cornell and obtains the best ACC, NMI,
and ARI on Chameleon.
Existing heterophily-aware methods mainly alleviate unreliable topology
through graph reconstruction, adaptive filtering, graph augmentation, or
reliable neighborhood mining. However, reconstructed structures may discard
useful observed relations or introduce unsupported connections, while
reliability signals are often used only before the final clustering stage.
\method{} instead separates observed relational support from transition
reliability, composes calibrated transitions along observed paths into a
higher-order trusted affinity, and directly partitions this affinity using
TNCut. The results therefore support our motivation that heterophilic edges
should be retained as path support, but should not be uniformly treated as
same-cluster evidence.

\begin{figure*}[t!]
    \centering
    \includegraphics[width=0.97\textwidth]{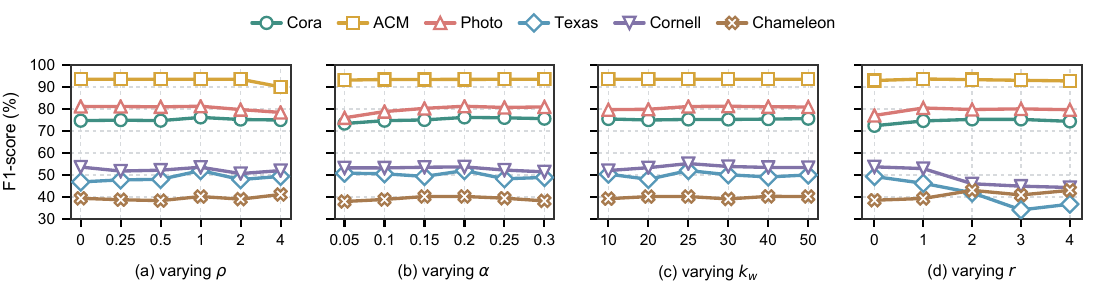}
    \caption{Hyperparameter sensitivity with respect to $\rho_{\mathrm{TNCut}}$, $\alpha$, $k_w$, and $r$.}
    \label{fig:parameter-sensitivity}
\end{figure*}

\vspace{-0.3cm}
\subsection{Ablation Study}
\label{subsec:ablation-study}

We conduct two complementary ablations: one removes TNCut, TPA,
or ADC, and the other varies the shared affinity to assess transition
calibration and higher-order diffusion.

\stitle{Objective ablation.}
We construct three variants of \method{}: \textit{w/o TNCut} removes the
partition-oriented objective on $\mathbf{W}$;
\textit{w/o TPA} removes Trusted Proximity Alignment; and
\textit{w/o ADC} removes Attribute Distribution Consistency.
All remaining components and configurations are kept unchanged. As shown in Figure \ref{fig:ablation_loss}, we have the following observations. (1) Removing TNCut produces the
most evident degradation on heterophilic benchmarks such as Texas and
Cornell, supporting its role as the primary partition-oriented objective on
the trusted graph. (2) Removing TPA also reduces
performance on several datasets, indicating that the trusted affinity should
not only supervise the soft partition but should also be transferred into the
representation used for final clustering. (3) The effect of ADC is more
moderate and dataset-dependent, which is consistent with its role as an
auxiliary regularizer for the two attribute-induced views.

\stitle{Trusted-affinity source ablation.}
We replace the affinity shared by TNCut and TPA.
Using $\mathbf{A}$ evaluates direct optimization on the observed graph.
Using $\mathbf{A}\odot\mathbf{S}$ introduces one-hop transition
reliability calibration without higher-order diffusion.
Using $\operatorname{PPR}(\mathbf{A})$ applies higher-order diffusion
without transition reliability calibration. The complete model uses
$\mathbf{W}$, which combines calibrated transition support, PPR diffusion,
top-$k_w$ sparsification, normalization, and symmetrization. Table~\ref{tab:graph-source-ablation} shows that one-hop transition calibration improves the average ACC from
70.9 to 72.2, while higher-order diffusion without semantic
calibration increases it to 72.7. Combining transition calibration and higher-order diffusion in
$\mathbf W$ achieves the best result on all six benchmarks and
raises the average ACC to 73.5, supporting their complementary roles.

\begin{table}[!t]
    \centering
    \renewcommand{\arraystretch}{1.2}
    \setlength{\tabcolsep}{3.1pt}
    \resizebox{0.9\columnwidth}{!}{%
    \begin{tabular}{c|cc|cc}
        \hline
        \multirow{2}{*}{Dataset}
        & \multicolumn{2}{c|}{One-hop Affinity}
        & \multicolumn{2}{c}{Higher-order Affinity} \\
        \cline{2-5}
        & $\mathbf{A}$
        & $\mathbf{A}\odot\mathbf{S}$
        & $\operatorname{PPR}(\mathbf{A})$
        & $\mathbf{W}$ \\
        \hline
        Cora
        & $76.1{\pm}0.9$
        & $76.6{\pm}0.9$
        & $76.7{\pm}1.1$
        & $\mathbf{78.0{\pm}1.3}$ \\

        ACM
        & $88.3{\pm}2.2$
        & $90.0{\pm}2.5$
        & $93.0{\pm}0.2$
        & $\mathbf{93.6{\pm}0.2}$ \\

        Photo
        & $81.6{\pm}0.8$
        & $82.4{\pm}0.4$
        & $82.1{\pm}0.6$
        & $\mathbf{82.6{\pm}0.5}$ \\

        Texas
        & $70.0{\pm}1.8$
        & $72.4{\pm}1.9$
        & $72.3{\pm}1.4$
        & $\mathbf{72.6{\pm}1.0}$ \\

        Cornell
        & $68.0{\pm}0.7$
        & $69.1{\pm}0.7$
        & $69.1{\pm}1.6$
        & $\mathbf{70.5{\pm}1.2}$ \\

        Chameleon
        & $41.6{\pm}0.4$
        & $42.7{\pm}0.4$
        & $43.2{\pm}0.2$
        & $\mathbf{43.6{\pm}0.5}$ \\
        \hline
        Average
        & 70.9
        & 72.2
        & 72.7
        & \textbf{73.5} \\
        \hline
    \end{tabular}%
    }
    \caption{Comparison of different trusted-affinity sources.
    Results are mean$\pm$std ACC over five independent runs.}
    \label{tab:graph-source-ablation}
\end{table}

\subsection{Parameter Sensitivity}
\label{subsec:exp-sensitivity}

We examine the following parameter sensitivity: the relative TNCut weight
$\rho_{\mathrm{TNCut}}$, PPR restart probability $\alpha$,
trusted-neighborhood size $k_w$, and graph-filtering order $r$.
They respectively control partition supervision, diffusion locality,
trusted-graph sparsity, and structural smoothing of the graph-filtered
attribute view. We follow a one-factor-at-a-time protocol: one parameter is
varied while all remaining settings are fixed to their main-experiment values. Because the numerical scale of $\lambda_{\mathrm{TNCut}}$ differs across
datasets, we define $\rho_{\mathrm{TNCut}}
    =
    \lambda_{\mathrm{TNCut}}/
    \lambda_{\mathrm{TNCut}}^{\star}$, where $\lambda_{\mathrm{TNCut}}^{\star}$ is the dataset-specific default
value in Section D of our full paper. 
Sensitivity curves are reported on the six representative benchmarks used in
the main comparison, covering both homophilic and heterophilic settings. As shown in Figure \ref{fig:parameter-sensitivity}, the sensitivity curves show that \method{} is generally stable around the
default settings. For the relative TNCut weight, setting
$\rho_{\mathrm{TNCut}}=0$ leads to a clear drop on heterophilic graphs such as
Texas, while overly large values can hurt performance on ACM and Chameleon.
This confirms that TNCut is useful but should remain balanced with the
representation-level objectives. The method is also relatively stable with
respect to the PPR restart probability $\alpha$ and the trusted-neighborhood
size $k_w$, indicating that the performance gain is not caused by a narrowly
tuned PPR configuration. The curve with respect to the graph-filtering order $r$ shows
that a moderate amount of graph filtering is helpful, while excessive filtering
may mix heterophilic neighbors and weaken attribute discrimination. Other parameter sensitivities with respect to
$\lambda_{\mathrm{ADC}}$ and $\lambda_{\mathrm{TPA}}$ are reported in Section F of our full paper.

\section{Conclusion}
\label{sec:conclusion}

In this paper, we presented \method{}, a heterophily-aware attributed graph clustering framework. Rather than directly treating observed edges as same-cluster evidence or aggressively reconstructing the graph, \method{} preserves the observed topology as relational support and calibrates the clustering reliability of supported transitions through dual-view semantic agreement. The calibrated transitions are further composed through Personalized PageRank-based trust diffusion to construct a higher-order trusted graph, which is directly optimized by Trusted Normalized Cut. Trusted Proximity Alignment and Attribute Distribution Consistency provide complementary structural and attribute regularization. Extensive experiments on ten homophilic and heterophilic attributed graphs demonstrate the effectiveness of our solutions when compared to eleven competitor baselines.

\clearpage
\section*{Acknowledgments}
The work is supported in part by the Natural Science Foundation of China (No. 62402399 and 72374173), and the Fundamental Research Funds for the Central Universities (No. SWU-XDJH202303).

\bibliography{aaai2027}
\clearpage
\appendix

\section{Appendix A: Additional Preliminaries}

\stitle{Normalized cut.}  Spectral clustering is one of the most representative clustering algorithms, in which normalized cut denotes the classical objective function (or criterion) that is optimized during the clustering process \cite{vonluxburg2007tutorial,DBLP:journals/tbd/LinHCYLJ25,DBLP:journals/eswa/HeLYLJW24,DBLP:conf/cikm/LinYWWZ0024}. Specifically, normalized cut compares the affinity crossing a cluster boundary with
the total affinity incident to that cluster. Let
$\mathbf M\in\mathbb R_{\geq 0}^{n\times n}$ be symmetric and nonnegative,
$\mathbf D_{\mathbf M}=\operatorname{diag}(\mathbf M\mathbf 1)$, and
$\mathcal C=\{C_1,\ldots,C_K\}$ a partition satisfying
$\operatorname{vol}_{\mathbf M}(C_k)>0$ for every $k$. With
$\operatorname{vol}_{\mathbf M}(C)=\sum_{i\in C}\sum_j M_{ij}$ and
$\operatorname{cut}_{\mathbf M}(C,\bar C)
=\sum_{i\in C}\sum_{j\notin C}M_{ij}$, its normalized cut \cite{shi2000normalized} is
\begin{equation}
    \operatorname{NCut}_{\mathbf M}(\mathcal C)
    =
    \sum_{k=1}^{K}
    \frac{\operatorname{cut}_{\mathbf M}(C_k,\bar C_k)}
         {\operatorname{vol}_{\mathbf M}(C_k)}.
    \label{eq:pre-ncut}
\end{equation}
Volume normalization prevents low-volume groups from being favored merely
because they have small absolute boundary weight. The objective nevertheless
inherits the semantics of its affinity matrix. TrustCut therefore evaluates
the cut on the trusted graph $\mathbf W$ rather than directly on the observed
adjacency. Lemma~\ref{prop:tncut-relaxation} gives the corresponding hard-partition
identity.

\stitle{Graph propagation.}
Rather than stacking message-passing GNN layers, \method{} performs
a preset number of graph-propagation steps before learnable encoding
\cite{kipf2016variational,wu2019simplifying,DBLP:conf/mir/YuLLWOJ24,DBLP:conf/mir/LiuLYOZY025,DBLP:journals/eswa/YeLLLW26}. Specifically, it constructs
\begin{equation}
    \mathbf X^{(1)}=\mathbf X,
    \qquad
    \mathbf X^{(2)}=\widehat{\mathbf A}^{\,r}\mathbf X,
    \label{eq:supp-dual-view-inputs}
\end{equation}
and we can obtain
\begin{equation}
    \mathbf Z^{(v)}
    =
    \operatorname{Norm}\!\left(
    f_v(\mathbf X^{(v)})
    \right),
    \qquad v\in\{1,2\},
    \label{eq:supp-dual-view-encoding}
\end{equation}
where $f_1$ and $f_2$ are separately parameterized MLP encoders.
The propagation order $r$ is finite and fixed rather than determined
by a convergence criterion. When $r=0$, the two input views coincide,
but they remain processed by different encoders.

\section{Appendix B: Trusted Graph Construction}

\label{app:trusted-construction}
Observed transitions are first calibrated by semantic agreement.
Their reliability is then propagated across multiple hops to
construct the trusted graph.
The fused dual-view representation is
$\mathbf H=[\mathbf Z^{(1)}\Vert\mathbf Z^{(2)}]$.
The semantic-agreement matrix $\mathbf S$ is obtained by applying the
nonnegativity and row-wise rescaling operations defined in the main paper
to the normalized pairwise similarities of $\mathbf H$. During each
trusted-graph refresh, $\mathbf H$ is detached before $\mathbf S$ is
computed. Before row normalization, we remove
its diagonal. A unit self-loop is inserted only when the resulting row is
empty. If $\widetilde{\mathbf G}$ denotes this processed matrix, the transition
matrix is
\begin{equation}
    \begin{aligned}
    \mathbf P
    &=\operatorname{RowNorm}(\widetilde{\mathbf G}),\\
    P_{ij}
    &=
    \frac{A_{ij}S_{ij}}{\sum_{m\neq i}A_{im}S_{im}}
    \quad (i\neq j),
    \end{aligned}
    \label{eq:supp-transition}
\end{equation}
for each nonempty off-diagonal row. An empty row instead has $P_{ii}=1$.
The resulting $\mathbf P$ is nonnegative and row-stochastic. Because
$A_{ij}=0$ implies $G_{ij}=0$, calibration changes the strengths of observed
transitions without adding unsupported one-hop semantic edges. For $\alpha\in(0,1)$, the PPR \cite{page1999pagerank} target is
\begin{equation}
    \begin{split}
    \mathbf T^\star
    &=
    \alpha[\mathbf I-(1-\alpha)\mathbf P]^{-1}\\
    &=
    \alpha\sum_{\ell=0}^{\infty}
    (1-\alpha)^\ell\mathbf P^\ell.
    \end{split}
    \label{eq:supp-ppr-target}
\end{equation}
The inverse characterizes the target but is not evaluated directly. Starting
from $\widetilde{\mathbf T}^{(0)}=\alpha\mathbf I$, the implementation uses
\begin{equation}
    \widetilde{\mathbf T}^{(\ell+1)}
    =
    \alpha\mathbf I+(1-\alpha)\mathbf P
    \widetilde{\mathbf T}^{(\ell)}.
    \label{eq:supp-ppr-iteration}
\end{equation}
The $(i,j)$ entry of $\mathbf P^\ell$ sums products of transition probabilities
over length-$\ell$ walks from $i$ to $j$. Off-diagonal steps use the observed
support. Only an empty row receives a self-retaining transition. The finite
iterate contains paths of length at most $L$. Unrolling the recurrence gives $
    \widetilde{\mathbf T}^{(L)}=
    \alpha\sum_{\ell=0}^{L}(1-\alpha)^\ell\mathbf P^\ell,
    \max_i\left\|
    \mathbf T^\star_{i:}-\widetilde{\mathbf T}^{(L)}_{i:}
    \right\|_1
    \leq(1-\alpha)^{L+1}.$
Each row of $\mathbf P^\ell$ has unit $\ell_1$ norm, which gives the error
bound. Thus, the finite approximation has a geometric row-wise error bound and
does not include paths longer than $L$.

The final trusted graph is
\begin{equation}
    \mathbf W
    =
    \operatorname{Sym}\!\left(
    \operatorname{RowNorm}\!\left(
    \operatorname{TopK}_{k_w}(
    \widetilde{\mathbf T}^{(L)})
    \right)\right),
    \label{eq:supp-trusted-graph}
\end{equation}
where $\operatorname{Sym}(\mathbf M)=(\mathbf M+\mathbf M^\top)/2$.
Top-$k_w$ sparsification is applied row-wise before normalization. The
intermediate matrices need not be symmetric, whereas $\mathbf W$ is symmetric
by construction.

\section{Appendix C: Proofs of Theoretical Results}

\stitle{Lemma 1.}
\emph{Weighted-homophily characterization.}
For a nonnegative matrix $\mathbf M$ with positive off-diagonal mass, define
\begin{equation}
    h_{\mathbf M}^{\mathrm{off}}
    =
    \frac{\sum_{i\neq j}M_{ij}\mathbb I(y_i=y_j)}
         {\sum_{i\neq j}M_{ij}}.
    \label{eq:supp-weighted-homophily}
\end{equation}
Let the same-cluster and cross-cluster masses of $\mathbf A$ be $a_+=\sum_{i\neq j}A_{ij}\mathbb I(y_i=y_j),
    a_-=\sum_{i\neq j}A_{ij}\mathbb I(y_i\neq y_j),
    \mu_+=\frac{1}{a_+}\sum_{i\neq j}
    A_{ij}S_{ij}\mathbb I(y_i=y_j),
    \mu_-=\frac{1}{a_-}\sum_{i\neq j}
    A_{ij}S_{ij}\mathbb I(y_i\neq y_j).$ For $\mathbf G=\mathbf A\odot\mathbf S$, assume that
$a_+>0$, $a_->0$, and
$a_+\mu_+ + a_-\mu_->0$. Then, we have $
    h_{\mathbf G}^{\mathrm{off}}
    -h_{\mathbf A}^{\mathrm{off}}
    =
    \frac{
    h_{\mathbf A}^{\mathrm{off}}
    (1-h_{\mathbf A}^{\mathrm{off}})
    }{
    h_{\mathbf A}^{\mathrm{off}}\mu_+
    +(1-h_{\mathbf A}^{\mathrm{off}})\mu_-
    }
    (\mu_+-\mu_-).$
Consequently, $h_{\mathbf G}^{\mathrm{off}}
    \geq h_{\mathbf A}^{\mathrm{off}}
    \quad\Longleftrightarrow\quad
    \mu_+\geq\mu_-.$

\emph{Proof.}
The quantities $\mu_+$ and $\mu_-$ are the $\mathbf A$-weighted mean
semantic agreements on same-cluster and cross-cluster observed
transitions, respectively. Hence their total calibrated masses in
$\mathbf G$ are $a_+\mu_+$ and $a_-\mu_-$. Substituting these masses
into Eq.~\eqref{eq:supp-weighted-homophily} yields the stated identity.
The denominator is positive under the assumptions of Lemma~1, and
$0<h_{\mathbf A}^{\mathrm{off}}<1$. Hence the difference has the sign of
$\mu_+-\mu_-$, proving the stated equivalence.~\qedsymbol

\stitle{Lemma 2.}
\emph{Hard-partition identity.}
For any hard partition
$\mathcal C=\{C_1,\ldots,C_K\}$ with positive trusted volume for
every cluster, the hard TNCut objective on $\mathbf W$ equals
$\operatorname{NCut}_{\mathbf W}(\mathcal C)$.

\emph{Proof.}
Consider cluster $C_k$ of a hard partition and let $\mathbf y_k$ be its
indicator. Write $\operatorname{assoc}_{\mathbf W}(C_k,C_k)$ for the total
affinity between pairs of nodes in $C_k$.
Using
$\operatorname{vol}_{\mathbf W}(C_k)
=\operatorname{assoc}_{\mathbf W}(C_k,C_k)
+\operatorname{cut}_{\mathbf W}(C_k,\bar C_k)$, we obtain
\begin{equation*}
    \begin{aligned}
    \mathbf y_k^\top\mathbf W\mathbf y_k
    &=\operatorname{assoc}_{\mathbf W}(C_k,C_k),\\
    \mathbf y_k^\top\mathbf D_{\mathbf W}\mathbf y_k
    &=\operatorname{vol}_{\mathbf W}(C_k),\\
    1-
    \frac{\mathbf y_k^\top\mathbf W\mathbf y_k}
         {\mathbf y_k^\top\mathbf D_{\mathbf W}\mathbf y_k}
    &=
    \frac{\operatorname{cut}_{\mathbf W}(C_k,\bar C_k)}
         {\operatorname{vol}_{\mathbf W}(C_k)}.
    \end{aligned}
\end{equation*}
The last equality holds for every cluster of positive trusted volume. Summing
over $k$ yields Eq.~\eqref{eq:pre-ncut} for $\mathbf W$, so the hard TNCut
objective is precisely NCut on the trusted affinity.  \qedsymbol

\stitle{Theorem 1.}
\emph{Complexity of trusted-graph construction.}
Let $m$ denote the number of nonzero observed transitions and let
$\mathbf H\in\mathbb R^{n\times d_h}$. Constructing one trusted graph
requires
$
    \mathcal O\!\left(
    n^2d_h+Lmn+n^2\log(1+k_w)
    \right)$
time and
$\mathcal O(n^2+m+nd_h)$ space. With fixed
$d_h$, $\alpha$, $\varepsilon_{\mathrm{ppr}}$, and $k_w$, and
$m=\mathcal O(n)$, both bounds reduce to $\mathcal O(n^2)$.

\emph{Proof.}
Computing pairwise similarity from
$\mathbf H\in\mathbb R^{n\times d_h}$ costs
$\mathcal O(n^2d_h)$ time and $\mathcal O(n^2)$ space. Restricting the
similarities to the observed support and normalizing
$\mathbf G=\mathbf A\odot\mathbf S$ costs $\mathcal O(m)$.
Each sparse--dense multiplication
$\mathbf P\widetilde{\mathbf T}^{(\ell)}$ costs
$\mathcal O(mn)$, and the $L$ diffusion steps therefore cost
$\mathcal O(Lmn)$. Row-wise Top-$k_w$ selection adds
$\mathcal O(n^2\log(1+k_w))$ time. Combining these terms yields the stated time and space bounds.
For the tolerance used in the main paper,
$L=\max\{0,\lceil\log\varepsilon_{\mathrm{ppr}}/
\log(1-\alpha)\rceil-1\}$. Under the fixed-parameter and sparse-graph
assumptions stated above, both bounds reduce to $\mathcal O(n^2)$. \qedsymbol

\stitle{Remark.} Lemma~1 gives a
conditional characterization of one-hop calibration, Lemma~2 interprets
TNCut for a fixed trusted graph, and Theorem~1 characterizes one
trusted-graph refresh; none of them guarantees recovery of the
ground-truth partition. The affinity results reported
below are empirical diagnostics rather than theoretical
guarantees.

\section{Appendix D: Detailed Experimental Setup}

\stitle{Datasets.}
We evaluate \method{} on ten public attributed graph benchmarks,
including Cora and CiteSeer~\cite{yang2016revisiting}, ACM~\cite{bo2020sdcn},
Photo and Computers~\cite{mcauley2015image,shchur2018pitfalls}, and Texas, Cornell, Wisconsin,
Chameleon, and Squirrel~\cite{pei2020geomgcn}.
Cora, CiteSeer, ACM, Photo, and Computers are relatively
homophilic, whereas Texas, Cornell, Wisconsin, Chameleon, and
Squirrel are heterophilic.
The number of clusters $K$ is set to the number of ground-truth
classes. Dataset statistics are reported in Table~\ref{tab:dataset-statistics}. Self-loops are excluded from the reported graph statistics
and are introduced only when constructing the normalized
propagation matrix $\widehat{\mathbf A}$~\cite{kipf2016variational}.
In Table~\ref{tab:dataset-statistics}, \#Edges counts the directed off-diagonal entries in
the original adjacency matrix, whereas HR denotes the
off-diagonal edge homophily ratio~\cite{zhu2020beyond}, computed
after symmetrizing the observed graph and removing self-loops.

\stitle{Baselines.}
We compare \method{} with eleven representative attributed graph
clustering methods: SDCN~\cite{bo2020sdcn},
DFCN~\cite{tu2021dfcn}, DCRN~\cite{liu2022dcrn},
SCGC~\cite{liu2022simple}, HSAN~\cite{liu2023hsan},
DGCN~\cite{pan2023beyond}, HoLe~\cite{gu2023homophily},
AHGFC~\cite{wen2024ahgfc}, FPGC~\cite{xie2025fpgc},
RAGC~\cite{li2025ragc}, and
NeuCGC~\cite{peng2026trustworthy}.
All baseline results are obtained by rerunning the corresponding
implementations. We adopt official or author-recommended
configurations whenever available; otherwise, the parameters are
tuned within the ranges specified in the corresponding papers.
Each method is evaluated over five independent runs.

\stitle{Metrics.}
Following widely used clustering evaluation protocols
\cite{liu2026survey,bo2020sdcn,zhu2024dyfss}, we evaluate clustering quality
using Clustering Accuracy (ACC), Macro-F1 Score (F1),
Normalized Mutual Information (NMI), and Adjusted Rand
Index (ARI). ACC and F1 assess label-level agreement after
cluster--label matching, whereas NMI and ARI evaluate
partition agreement from information-theoretic and pairwise
perspectives, respectively. Higher values indicate better
performance for all four metrics.

\stitle{Parameters.}
For \method{}, the training budget is selected from
$\{200,500,1000\}$ epochs. We conduct a coarse dataset-specific
search over the graph-filtering order $r$, PPR restart probability
$\alpha$, row-wise Top-\(k_w\) sparsification budget before symmetrization, and the weights
$\lambda_{\mathrm{TNCut}}$, $\lambda_{\mathrm{TPA}}$, and
$\lambda_{\mathrm{ADC}}$.
The TPA and ADC temperatures are fixed to
$\tau_c=0.2$ and $\tau_{\mathrm{adc}}=0.1$,
respectively.

\stitle{Protocol and Implementation.} We report mean $\pm$ std from five runs with seeds $5,6,7,8,$ and $9$. At
inference, K-means \cite{macqueen1967kmeans} is applied to the fused representation $\mathbf H$.
$\mathbf Q$ is used during training to evaluate TNCut and is not the reported
partition. Ground-truth labels are not used for representation learning,
trusted-graph construction, or gradient updates. Dataset-specific
hyperparameters are selected through a coarse evaluation-based search,
after which the selected configurations are fixed for the five reported
runs.
Experiments were conducted on a Linux server equipped with a 2.20 GHz
Intel Xeon Silver 4210 CPU, 1 TB RAM, and an NVIDIA RTX A4000 GPU with
16 GB memory.
The dataset-specific settings are listed in
Table~\ref{tab:supp-hyperparameters}. The parameters $r$, $\alpha$, and $k_w$
set the graph-filtering order, PPR restart probability, and number of retained
neighbors. With $r=0$, the filtered view reduces to the raw attributes; the
observed graph is still used in $\mathbf A\odot\mathbf S$ and PPR.

Trusted-graph construction and parameter optimization are performed in an
alternating manner. At a refresh epoch, the current fused representation is
detached to construct $\mathbf W$; the resulting graph is held fixed until the next refresh, which occurs
every 20 epochs. Consequently, TNCut updates both the encoders and the
assignment head, whereas TPA and ADC update only the
encoders. No gradient is propagated through semantic
calibration, PPR construction, or Top-$k_w$ sparsification.

\begin{table}[t]
    \centering
    \scriptsize
    \setlength{\tabcolsep}{2.4pt}
    \renewcommand{\arraystretch}{1.05}
    \resizebox{\columnwidth}{!}{%
    \begin{tabular}{lcccccccc}
        \toprule
        Dataset
        & Epochs
        & LR
        & $r$
        & $\alpha$
        & $k_w$
        & $\lambda_{\mathrm{TNCut}}$
        & $\lambda_{\mathrm{TPA}}$
        & $\lambda_{\mathrm{ADC}}$ \\
        \midrule
        Cora       & 500  & 1e-4 & 4 & 0.20 & 30 & 500  & 0.4 & 0.8 \\
        CiteSeer   & 500  & 1e-4 & 6 & 0.10 & 30 & 1900 & 0.1 & 1.0 \\
        ACM        & 500  & 1e-4 & 1 & 0.25 & 30 & 100  & 0.1 & 0.5 \\
        Photo      & 500  & 1e-4 & 2 & 0.20 & 30 & 100  & 0.8 & 0.3 \\
        Computers  & 500  & 1e-4 & 3 & 0.20 & 30 & 100  & 0.2 & 0.3 \\
        Texas      & 1000 & 1e-4 & 0 & 0.20 & 25 & 3000 & 0.1 & 0.9 \\
        Cornell    & 1000 & 1e-4 & 0 & 0.15 & 25 & 3000 & 0.1 & 0.3 \\
        Wisconsin  & 1000 & 1e-4 & 0 & 0.20 & 25 & 1600 & 0.4 & 0.1 \\
        Chameleon  & 500  & 1e-4 & 0 & 0.20 & 25 & 2400 & 0.1 & 0.3 \\
        Squirrel   & 500  & 1e-4 & 0 & 0.20 & 25 & 400  & 0.1 & 0.3 \\
        \bottomrule
    \end{tabular}%
    }
    \caption{Dataset-specific configurations of \method{}.
    LR denotes the learning rate; $r$, $\alpha$, and $k_w$ denote the
    graph-filtering order, restart probability, and trusted-neighborhood
    size, respectively. $\lambda_{\mathrm{TNCut}}$,
    $\lambda_{\mathrm{TPA}}$, and $\lambda_{\mathrm{ADC}}$ denote the weights
    of the TNCut, TPA, and ADC losses.}
    \label{tab:supp-hyperparameters}
\end{table}

\section{Appendix E: Algorithm Description}
Algorithm~\ref{alg:trustcut} summarizes the complete training and
inference procedure of \method{}. At each training epoch, the two
attribute views are encoded and fused into the node representation
$\mathbf H$. At each trusted-affinity refresh epoch, semantic agreement
is computed from $\operatorname{StopGrad}(\mathbf H)$ to calibrate the
observed-edge transitions, after which PPR propagation and row-wise
Top-$k_w$ sparsification are applied to update the trusted affinity
$\mathbf W$. The model parameters are then optimized using the joint
training objective while $\mathbf W$ remains fixed between two
consecutive refreshes. After training, the final cluster assignments
are obtained by applying K-means to $\mathbf H$, rather than by taking
the row-wise maximum of the training-time soft assignment matrix
$\mathbf Q$.
\begin{algorithm}[t]
\caption{Training and inference procedure of \method{}}
\label{alg:trustcut}
\small
\begin{algorithmic}[1]

\REQUIRE Adjacency matrix $\mathbf A$, attribute matrix $\mathbf X$,
number of clusters $K$, propagation order $r$

\ENSURE Predicted cluster labels $\widehat{\mathbf y}$

\STATE $\mathbf X^{(1)} \gets \mathbf X$
\STATE $\mathbf X^{(2)} \gets \widehat{\mathbf A}^{\,r}\mathbf X$

\FOR{$e=1,\ldots,E$}

    \STATE Encode $\mathbf X^{(1)}$ and $\mathbf X^{(2)}$ to obtain
    $\mathbf Z^{(1)}$ and $\mathbf Z^{(2)}$

    \STATE $\mathbf H
    \gets
    [\mathbf Z^{(1)} \Vert \mathbf Z^{(2)}]$

    \IF{$e$ is a trusted-graph refresh epoch}

        \STATE $\mathbf S
        \gets
        \operatorname{Sim}
        \bigl(\operatorname{StopGrad}(\mathbf H)\bigr)$

        \STATE $\mathbf G
        \gets
        \mathbf A \odot \mathbf S$

        \STATE Process \(\mathbf G\) according to Eq.~\eqref{eq:supp-transition} and row-normalize it to obtain \(\mathbf P\)

        \STATE Obtain $\widetilde{\mathbf T}^{(L)}$ using
        $L$ iterations of Eq.~\eqref{eq:supp-ppr-iteration}
        
        \STATE Apply row-wise Top-$k_w$ sparsification to
        $\widetilde{\mathbf T}^{(L)}$
        
        \STATE Row-normalize and symmetrize the result to obtain
        $\mathbf W$

    \ENDIF

    \STATE Compute the soft cluster assignment matrix $\mathbf Q$

    \STATE Compute
    $\mathcal L_{\mathrm{TNCut}}$,
    $\mathcal L_{\mathrm{ADC}}$, and
    $\mathcal L_{\mathrm{TPA}}$

    \STATE Update the model parameters by gradient descent

\ENDFOR

\STATE Recompute $\mathbf H$ using the trained encoders

\STATE $\widehat{\mathbf y}
\gets
\operatorname{KMeans}(\mathbf H,K)$

\RETURN $\widehat{\mathbf y}$

\end{algorithmic}
\end{algorithm}

\section{Appendix F: Additional Experiments}

\subsection{Additional Comparison with Baselines}
\label{app:additional-results}
Table~\ref{tab:supp-additional-results} reports the complete comparison on
CiteSeer, Computers, Wisconsin, and Squirrel. Across the resulting 16 dataset--metric combinations, \method{} achieves the
best or tied-best mean in 13 cases and the second-best mean in the remaining
three, yielding the best overall average rank of 1.2. The clearest advantage
appears on Computers, where \method{} leads all four metrics and exceeds the
closest competitor by 6.9 and 5.5 percentage points in F1 and NMI,
respectively. On Wisconsin, it achieves the best ACC, NMI, and ARI while
ranking second in F1. On Squirrel, it obtains the best ACC and F1, ties for
the best NMI, and ranks second in ARI. On CiteSeer, it ties for the best ACC,
leads F1 and ARI, and achieves the second-best NMI. These results show that
the advantage of \method{} extends beyond the six main benchmarks and remains
consistent across both homophilic and heterophilic graphs.

\begin{table*}[t]
    \centering
    \setlength{\tabcolsep}{1.5pt}
    \renewcommand{\arraystretch}{1.0}
    \resizebox{\textwidth}{!}{%
    \begin{tabular}{@{}lccccccccccccccccc@{}}
        \toprule
        \multirow{2}{*}{Method}
        & \multicolumn{4}{c}{CiteSeer}
        & \multicolumn{4}{c}{Computers}
        & \multicolumn{4}{c}{Wisconsin}
        & \multicolumn{4}{c}{Squirrel}
        & \multirow{2}{*}{Rank} \\
        \cmidrule(lr){2-5}
        \cmidrule(lr){6-9}
        \cmidrule(lr){10-13}
        \cmidrule(lr){14-17}
        & ACC & F1 & NMI & ARI
        & ACC & F1 & NMI & ARI
        & ACC & F1 & NMI & ARI
        & ACC & F1 & NMI & ARI
        & \\
        \midrule

        SDCN (2020)
        & $65.9{\pm}0.3$
        & $63.6{\pm}0.2$
        & $38.7{\pm}0.3$
        & $40.1{\pm}0.4$
        & $43.6{\pm}1.7$
        & $24.3{\pm}7.8$
        & $28.7{\pm}11.4$
        & $17.1{\pm}8.2$
        & $42.6{\pm}0.5$
        & $30.7{\pm}1.5$
        & $11.9{\pm}0.1$
        & $12.7{\pm}0.5$
        & $22.3{\pm}0.7$
        & $12.0{\pm}2.1$
        & $1.4{\pm}0.6$
        & $0.2{\pm}0.0$
        & $9.3$ \\

        DFCN (2021)
        & $69.9{\pm}0.2$
        & \cellcolor{blue!15}\underline{$64.7{\pm}0.2$}
        & $44.1{\pm}0.3$
        & $46.0{\pm}0.3$
        & $36.3{\pm}4.3$
        & $27.3{\pm}3.0$
        & $25.3{\pm}4.7$
        & $19.3{\pm}6.1$
        & $51.7{\pm}1.7$
        & $39.3{\pm}1.7$
        & $15.0{\pm}2.0$
        & $17.6{\pm}2.7$
        & $24.5{\pm}0.3$
        & $21.6{\pm}0.3$
        & $1.6{\pm}0.2$
        & $0.5{\pm}0.0$
        & $7.4$ \\

        DCRN (2022)
        & $52.2{\pm}4.2$
        & $48.3{\pm}4.4$
        & $24.0{\pm}1.9$
        & $23.4{\pm}2.6$
        & $50.4{\pm}4.6$
        & $35.8{\pm}3.7$
        & $41.1{\pm}1.6$
        & $37.5{\pm}6.6$
        & $47.3{\pm}0.2$
        & $40.5{\pm}0.9$
        & $15.6{\pm}0.3$
        & $13.2{\pm}0.3$
        & $26.2{\pm}0.7$
        & $22.1{\pm}1.7$
        & $3.3{\pm}0.4$
        & $2.6{\pm}0.5$
        & $7.3$ \\

        HSAN (2023)
        & $71.0{\pm}0.7$
        & $63.2{\pm}2.1$
        & $45.2{\pm}0.9$
        & $47.3{\pm}1.4$
        & \cellcolor{blue!15}\underline{$61.0{\pm}2.8$}
        & \cellcolor{blue!15}\underline{$49.1{\pm}4.9$}
        & \cellcolor{blue!15}\underline{$52.2{\pm}1.8$}
        & $41.7{\pm}3.4$
        & $49.8{\pm}2.9$
        & $34.0{\pm}2.5$
        & $14.4{\pm}2.4$
        & $11.7{\pm}2.8$
        & $28.2{\pm}0.2$
        & $26.5{\pm}0.2$
        & $3.1{\pm}0.1$
        & $2.9{\pm}0.2$
        & $4.9$ \\

        DGCN (2023)
        & $37.9{\pm}4.7$
        & $32.0{\pm}6.4$
        & $14.7{\pm}3.9$
        & $11.6{\pm}4.0$
        & $32.6{\pm}1.0$
        & $10.5{\pm}2.3$
        & $3.6{\pm}3.6$
        & $2.1{\pm}1.2$
        & $54.7{\pm}3.8$
        & $30.4{\pm}0.9$
        & $15.0{\pm}3.2$
        & $19.1{\pm}6.0$
        & $27.0{\pm}1.6$
        & $20.1{\pm}1.6$
        & $2.4{\pm}0.7$
        & $2.1{\pm}0.8$
        & $9.9$ \\

        HoLe (2023)
        & $67.4{\pm}0.1$
        & $62.8{\pm}0.1$
        & $41.5{\pm}0.1$
        & $42.7{\pm}0.1$
        & $39.0{\pm}4.1$
        & $26.1{\pm}0.3$
        & $40.2{\pm}0.4$
        & $23.6{\pm}0.5$
        & $36.2{\pm}0.0$
        & $31.2{\pm}0.0$
        & $9.5{\pm}0.0$
        & $5.0{\pm}0.0$
        & $25.0{\pm}0.1$
        & $23.8{\pm}0.1$
        & $0.9{\pm}0.0$
        & $0.8{\pm}0.0$
        & $9.0$ \\

        SCGC (2023)
        & $70.9{\pm}0.7$
        & $62.1{\pm}0.9$
        & $45.0{\pm}0.5$
        & $46.1{\pm}1.0$
        & $59.9{\pm}1.8$
        & $46.7{\pm}3.6$
        & $48.2{\pm}2.2$
        & \cellcolor{blue!15}\underline{$43.2{\pm}3.5$}
        & $45.9{\pm}4.6$
        & $35.3{\pm}2.7$
        & $14.7{\pm}1.9$
        & $11.1{\pm}3.4$
        & $27.9{\pm}0.2$
        & $26.6{\pm}1.1$
        & $3.8{\pm}0.2$
        & $2.8{\pm}0.2$
        & $5.7$ \\

        AHGFC (2024)
        & $44.3{\pm}3.1$
        & $41.9{\pm}3.0$
        & $19.9{\pm}2.4$
        & $16.7{\pm}2.2$
        & $35.1{\pm}1.7$
        & $10.9{\pm}6.4$
        & $5.7{\pm}6.9$
        & $4.9{\pm}7.5$
        & $71.0{\pm}1.6$
        & $50.6{\pm}1.8$
        & $42.5{\pm}2.3$
        & $51.1{\pm}3.1$
        & \cellcolor{blue!15}\underline{$34.1{\pm}0.3$}
        & \cellcolor{blue!15}\underline{$30.5{\pm}1.0$}
        & \cellcolor{blue!15}\underline{$8.1{\pm}0.2$}
        & \cellcolor{blue!30}\textbf{$7.7{\pm}0.5$}
        & $6.7$ \\

        FPGC (2025)
        & $70.9{\pm}0.6$
        & $62.8{\pm}1.6$
        & $44.8{\pm}0.8$
        & $46.0{\pm}0.9$
        & $33.0{\pm}0.9$
        & $19.7{\pm}1.8$
        & $20.3{\pm}3.2$
        & $7.4{\pm}2.5$
        & $46.8{\pm}2.2$
        & $30.0{\pm}4.7$
        & $15.2{\pm}5.4$
        & $10.3{\pm}3.1$
        & $28.5{\pm}0.2$
        & $23.4{\pm}2.4$
        & $4.2{\pm}0.7$
        & $3.2{\pm}0.3$
        & $7.5$ \\

        RAGC (2025)
        & \cellcolor{blue!15}\underline{$71.3{\pm}0.4$}
        & $62.5{\pm}1.1$
        & $45.3{\pm}0.5$
        & $46.5{\pm}0.6$
        & $58.5{\pm}1.5$
        & $44.4{\pm}1.4$
        & $50.3{\pm}1.6$
        & $41.6{\pm}4.4$
        & $43.4{\pm}4.7$
        & $31.3{\pm}20.8$
        & $11.6{\pm}3.6$
        & $6.8{\pm}3.1$
        & $27.6{\pm}0.1$
        & $27.3{\pm}1.2$
        & $3.7{\pm}0.0$
        & $2.6{\pm}0.0$
        & $6.2$ \\

        NeuCGC (2026)
        & \cellcolor{blue!30}\textbf{$72.9{\pm}0.5$}
        & $64.4{\pm}0.8$
        & \cellcolor{blue!30}\textbf{$47.2{\pm}0.6$}
        & \cellcolor{blue!15}\underline{$48.8{\pm}0.9$}
        & $54.7{\pm}0.7$
        & $45.3{\pm}2.3$
        & $50.7{\pm}1.0$
        & $39.1{\pm}2.2$
        & \cellcolor{blue!15}\underline{$74.8{\pm}1.6$}
        & \cellcolor{blue!30}\textbf{$57.4{\pm}4.1$}
        & \cellcolor{blue!15}\underline{$48.2{\pm}2.6$}
        & \cellcolor{blue!15}\underline{$54.7{\pm}3.2$}
        & $32.8{\pm}0.2$
        & $27.9{\pm}1.4$
        & \cellcolor{blue!30}\textbf{$8.7{\pm}0.4$}
        & $6.3{\pm}0.2$
        & \cellcolor{blue!15}\underline{$2.6$} \\

        \method{}
        & \cellcolor{blue!30}\textbf{$72.9{\pm}0.8$}
        & \cellcolor{blue!30}\textbf{$64.8{\pm}0.8$}
        & \cellcolor{blue!15}\underline{$46.8{\pm}0.6$}
        & \cellcolor{blue!30}\textbf{$48.9{\pm}1.2$}
        & \cellcolor{blue!30}\textbf{$62.1{\pm}2.0$}
        & \cellcolor{blue!30}\textbf{$56.0{\pm}3.6$}
        & \cellcolor{blue!30}\textbf{$57.7{\pm}2.4$}
        & \cellcolor{blue!30}\textbf{$44.0{\pm}1.1$}
        & \cellcolor{blue!30}\textbf{$75.7{\pm}1.2$}
        & \cellcolor{blue!15}\underline{$55.6{\pm}3.4$}
        & \cellcolor{blue!30}\textbf{$50.0{\pm}2.5$}
        & \cellcolor{blue!30}\textbf{$55.8{\pm}1.8$}
        & \cellcolor{blue!30}\textbf{$34.4{\pm}0.1$}
        & \cellcolor{blue!30}\textbf{$32.1{\pm}0.4$}
        & \cellcolor{blue!30}\textbf{$8.7{\pm}0.2$}
        & \cellcolor{blue!15}\underline{$7.0{\pm}0.1$}
        & \cellcolor{blue!30}\textbf{$1.2$} \\

        \bottomrule
    \end{tabular}%
    }
     \caption{Clustering results on four additional benchmarks
    (mean$\pm$std over five runs). The best and second-best results are
    highlighted in dark and light blue, respectively. Rank is computed
    over all 16 dataset--metric combinations using the reported means, and
    lower values are better.}
    \label{tab:supp-additional-results}
\end{table*}

\begin{figure*}[t]
    \centering
    \includegraphics[width=0.88\linewidth]
    {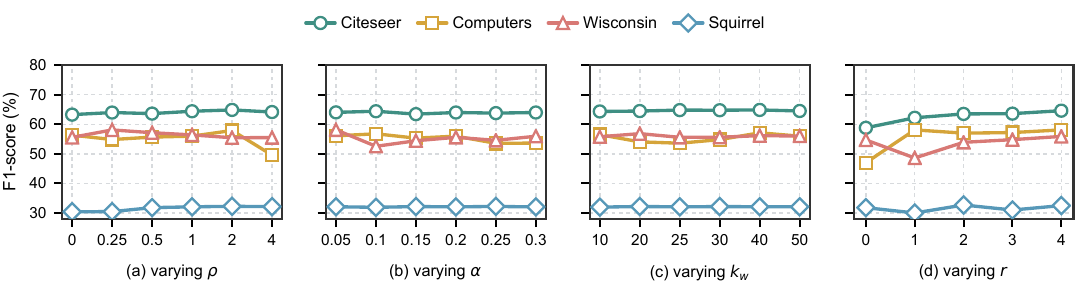}
    \caption{Additional hyperparameter sensitivity on CiteSeer,
    Computers, Wisconsin, and Squirrel. Each panel reports Macro-F1
    when varying $\rho_{\mathrm{TNCut}}$, $\alpha$, $k_w$, or $r$
    with all remaining settings fixed.}
    \label{fig:supp-parameter-sensitivity}
\end{figure*}

To complement the hyperparameter sensitivity analysis on the six
benchmarks in the main paper,
Figure~\ref{fig:supp-parameter-sensitivity} extends the same
one-factor-at-a-time evaluation to four additional benchmarks:
CiteSeer, Computers, Wisconsin, and Squirrel. We examine the relative
weight of the TNCut term $\rho_{\mathrm{TNCut}}$, the PPR restart
probability $\alpha$, the row-wise Top-$k_w$ sparsification budget,
and the graph-filtering order $r$, corresponding to panels (a)--(d),
respectively. For each parameter, we vary its value while keeping the
remaining settings fixed to their dataset-specific configurations.
Figure~\ref{fig:supp-parameter-sensitivity} reports the resulting
Macro-F1 scores.

\subsection{Robustness to Auxiliary-Loss Weights}
\label{app:auxiliary-sensitivity}
\begin{figure*}[tp]
    \centering
    \includegraphics[width=0.86\linewidth]
    {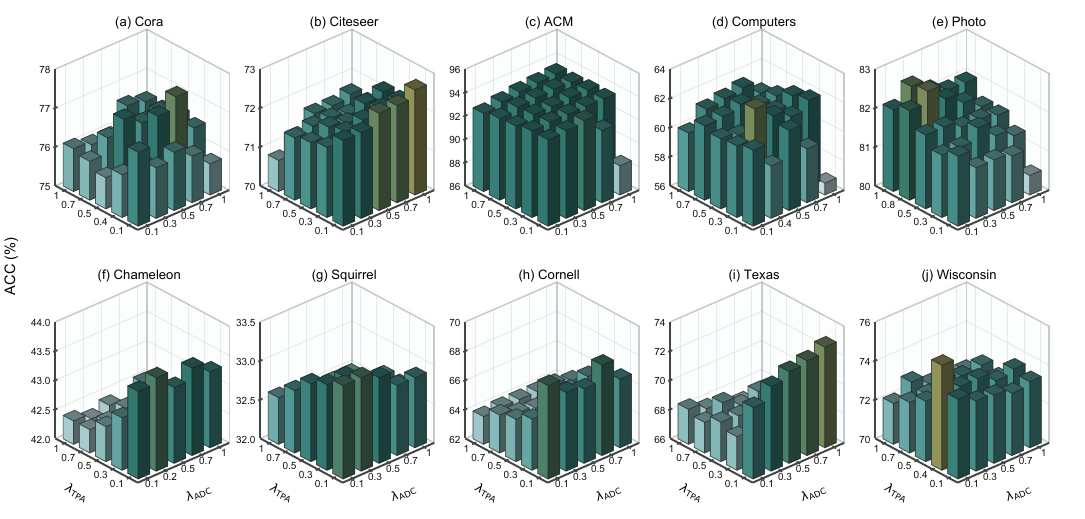}
    \caption{Joint sensitivity to $\lambda_{\mathrm{ADC}}$ and
    $\lambda_{\mathrm{TPA}}$ on the ten benchmarks.
    Bar height denotes ACC.}
    \label{fig:adc-align-Robustness}
\end{figure*}

We jointly vary $\lambda_{\mathrm{ADC}}$ and
$\lambda_{\mathrm{TPA}}$ on all ten benchmarks while keeping the
remaining settings fixed to their dataset-specific configurations.
Figure~\ref{fig:adc-align-Robustness} reveals
dataset-dependent interactions between the two auxiliary
loss weights. Moderate configurations generally remain
competitive, although
the useful balance between the two auxiliary terms remains
dataset-dependent. Extreme weight combinations may noticeably degrade
performance, indicating that the auxiliary losses should regularize,
rather than dominate, the partition-oriented TNCut objective.

\subsection{Post-hoc Diagnostics}
\begin{table}[t]
    \centering
    \renewcommand{\arraystretch}{1.08}
    \setlength{\tabcolsep}{3.0pt}
    \resizebox{0.9\columnwidth}{!}{%
    \begin{tabular}{c|cc|cc}
        \hline
        \multirow{2}{*}{Dataset}
        & \multicolumn{2}{c|}{One-hop Affinity}
        & \multicolumn{2}{c}{Higher-order Affinity} \\
        \cline{2-5}
        & $\mathbf A$
        & $\mathbf A\odot\mathbf S$
        & $\operatorname{PPR}(\mathbf A)$
        & $\mathbf W$ \\
        \hline
        Cora
        & 81.0
        & \textbf{84.4}
        & 78.9
        & 81.9 \\

        ACM
        & 82.1
        & 83.7
        & 85.7
        & \textbf{88.0} \\

        Photo
        & 82.7
        & \textbf{89.8}
        & 84.9
        & 89.4 \\

        Texas
        & 6.1
        & 5.9
        & 16.4
        & \textbf{16.9} \\

        Cornell
        & 12.2
        & 12.8
        & \textbf{22.4}
        & \textbf{22.4} \\

        Chameleon
        & 23.4
        & 25.2
        & 23.3
        & \textbf{29.7} \\
        \hline
    \end{tabular}%
    }
    \caption{Off-diagonal weighted homophily (\%) of different affinity
    constructions. Diagonal entries are excluded, and the largest value
    in each row is highlighted in bold.}
    \label{tab:supp-trusted-affinity}
\end{table}

We examine how semantic calibration and trust diffusion alter the
affinity structure. Specifically, we report the off-diagonal weighted
homophily defined in Eq.~\eqref{eq:supp-weighted-homophily}. Diagonal mass
is removed before calculation. $\operatorname{PPR}(\mathbf A)$ uses the same
restart probability, iteration budget, Top-$k_w$ sparsification,
normalization, and symmetrization as $\mathbf W$, but omits semantic
calibration. Table~\ref{tab:supp-trusted-affinity} shows that the final trusted graph
$\mathbf W$ has higher off-diagonal weighted homophily than the observed
adjacency $\mathbf A$ on all six main benchmarks. The improvements are
particularly clear on the heterophilic graphs, increasing from $6.1\%$
to $16.9\%$ on Texas, from $12.2\%$ to $22.4\%$ on Cornell, and from
$23.4\%$ to $29.7\%$ on Chameleon. However, the ordering of the
intermediate affinities is not monotonic. One-hop calibration slightly
reduces the value on Texas, whereas $\mathbf A\odot\mathbf S$ exceeds
the final $\mathbf W$ on Cora and Photo. Weighted homophily is therefore
used only as a post-hoc structural diagnostic, rather than as a training
objective or a direct proxy for clustering performance.

\subsection{Scalability}
\begin{figure*}[tp]
    \centering
    \includegraphics[width=0.86\linewidth]
    {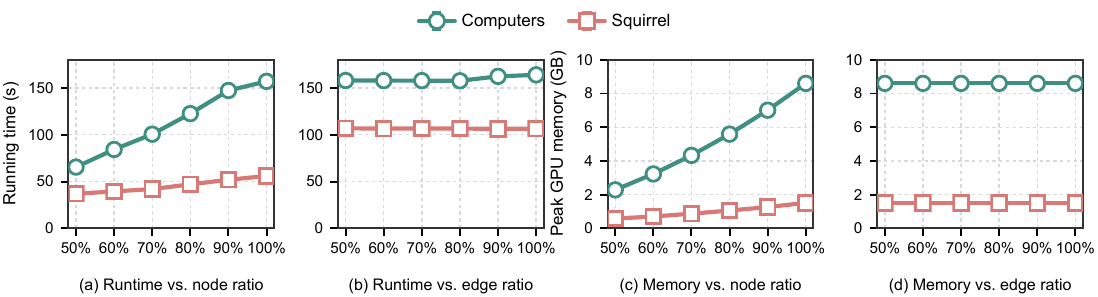}
    \caption{Scalability analysis of \method{} on Computers and Squirrel.
    Panels (a) and (b) report running time under increasing node and edge
    ratios, respectively, while panels (c) and (d) report the corresponding
    peak GPU memory consumption. Node scaling constructs induced subgraphs
    using different proportions of nodes, whereas edge scaling retains
    different proportions of observed edges while keeping the node set fixed.}
    \label{fig:supp-scalability}
\end{figure*}

We evaluate end-to-end training time and peak allocated GPU memory
on Computers and Squirrel by varying the retained node or edge ratio from
$50\%$ to $100\%$. Both node-scaling and edge-scaling results are averaged over five runs. Peak GPU
memory is measured using
\texttt{torch.cuda.max\_memory\_allocated()} during end-to-end training. Figure~\ref{fig:supp-scalability} shows that both running time and peak
GPU memory increase consistently under node scaling, with a more pronounced
increase on Computers. In contrast, varying only the retained edge ratio
produces much smaller changes in both measurements. This trend is consistent
with the $n\times n$ similarity, diffusion, and alignment computations:
changing the number of nodes directly changes their dimensions, whereas edge scaling primarily changes the sparse observed-transition support.

\subsection{Visualization}
\begin{figure*}[tp]
    \centering
        \subfigure[Raw feature]{\includegraphics[width=0.32\columnwidth]
        {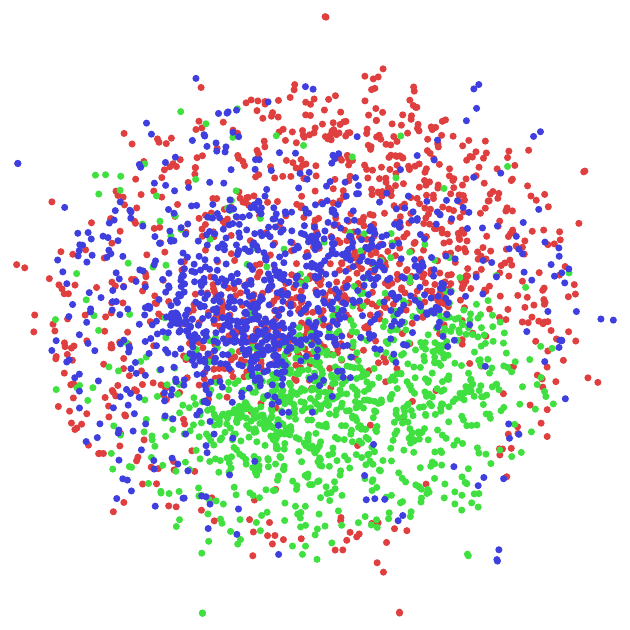}}
         \subfigure[FPGC]{\includegraphics[width=0.32\columnwidth]
        {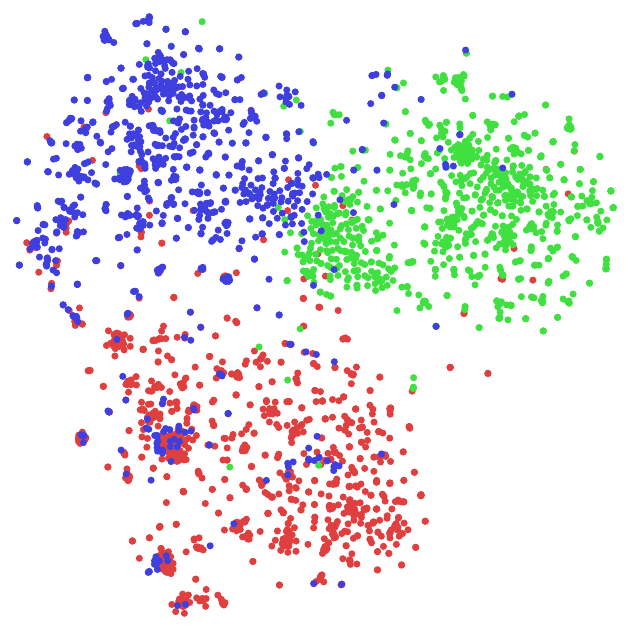}}
        \subfigure[HoLe]{ \includegraphics[width=0.32\columnwidth]
        {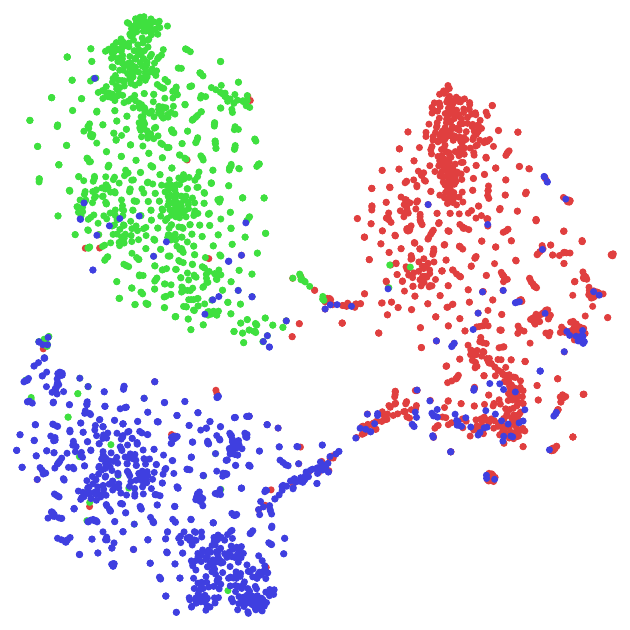}}
        \subfigure[RAGC]{ \includegraphics[width=0.32\columnwidth]
        {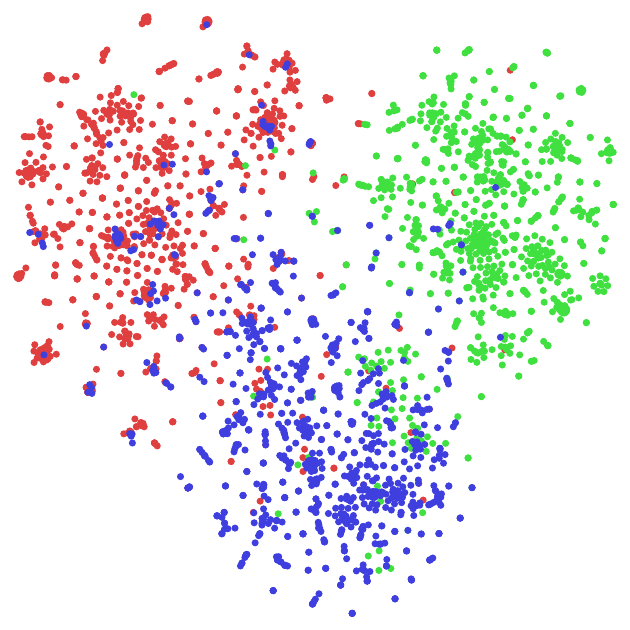}}
        \subfigure[NeuCGC]{ \includegraphics[width=0.32\columnwidth]
        {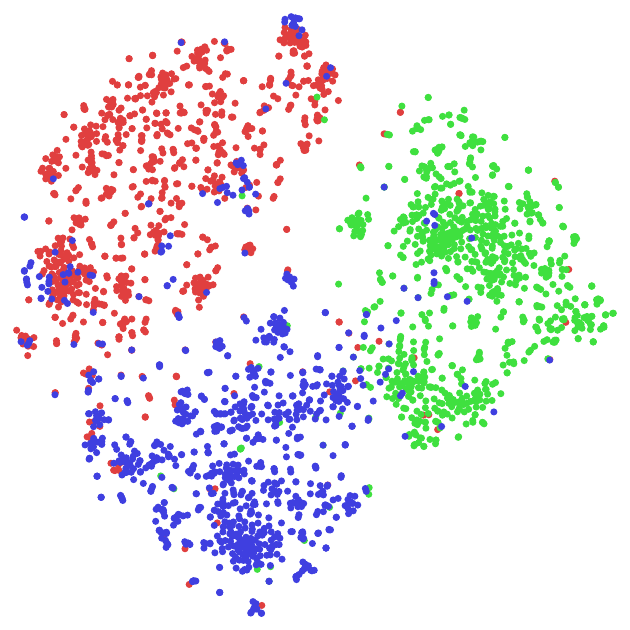}}
         \subfigure[\method{} (ours)]{\includegraphics[width=0.32\columnwidth]
        {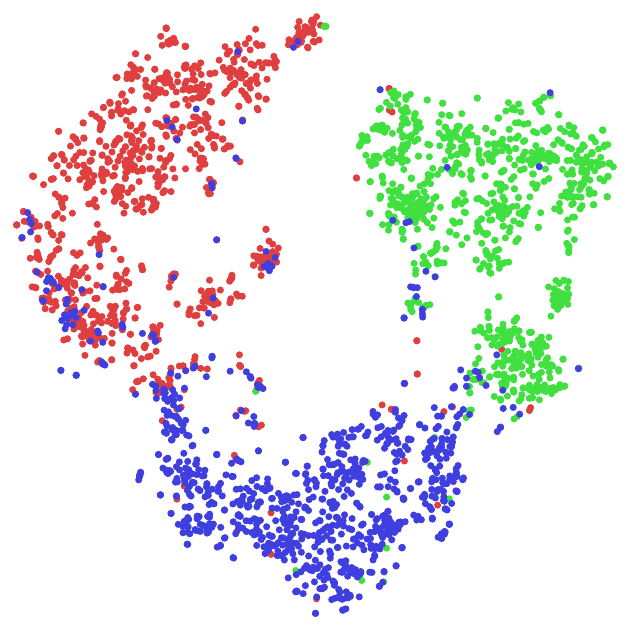}}
    \caption{Visualization of node representations on ACM using t-SNE.
    The panels compare raw features, FPGC, HoLe, RAGC, NeuCGC, and
    \method{}.}
    \label{fig:supp-tsne}
\end{figure*}

We  compare the raw attributes with the learned representations of five
clustering methods on ACM. All visualizations use identical t-SNE \cite{vandermaaten2008visualizing}
hyperparameters and the same random state. For each method, we visualize the
run whose ACC is closest to its five-run mean, avoiding selection of an
unusually favorable run. Figure~\ref{fig:supp-tsne} shows substantial overlap among the three classes
in the raw attributes. The baseline representations produce clearer cluster
structures, but still contain mixed boundary regions or scattered samples.
In comparison, the representation learned by \method{} forms three relatively
compact and well-separated groups. Since t-SNE is a nonlinear
two-dimensional projection, the visualization provides qualitative evidence
only and does not replace the quantitative clustering metrics.

\end{document}